\documentclass{article}
\usepackage{iclr2027_conference,times}
\usepackage{amsmath,amssymb,amsthm}
\usepackage{booktabs,graphicx,array,makecell}
\usepackage[table]{xcolor}
\usepackage{xspace}
\usepackage{xurl}
\usepackage{hyperref}
\usepackage{flafter}
\usepackage{placeins}
\usepackage{microtype}
\hypersetup{hidelinks}
\definecolor{deepgreen}{RGB}{0,100,0}

\newcommand{\framework}{ACUMEN\xspace}
\definecolor{acink}{HTML}{17354B}
\definecolor{acfull}{HTML}{A66330}
\definecolor{acclin}{HTML}{009688}
\colorlet{tabhead}{acink!13}
\colorlet{tabzebra}{black!4}
\colorlet{tabours}{acfull!14}
\colorlet{tabclin}{acclin!12}
\definecolor{deltaup}{HTML}{00796B}
\definecolor{deltadown}{HTML}{B5473A}
\newcommand{\up}[1]{$_{\color{deltaup}\uparrow#1}$}
\newcommand{\dn}[1]{$_{\color{deltadown}\downarrow#1}$}
\newcommand{\nochange}[1]{$_{\color{black!45}\pm#1}$}
\newcommand{\tabtop}{\Xhline{1.1pt}}
\newcommand{\tabmid}{\Xhline{0.7pt}}
\newcommand{\tabbot}{\Xhline{1.1pt}}
\newcommand{\tabsetup}{\renewcommand{\arraystretch}{1.16}\setlength{\tabcolsep}{5.5pt}}
\newtheorem{proposition}{Proposition}

\graphicspath{{figures/}}

\title{\framework: Decision-Aware Multimodal Distillation for Adaptive Cognitive Assessment}
\author{Wuyang Zhang \\
Department of Electrical \& Computer Engineering \\
University of Massachusetts Amherst \\
Amherst, MA, USA \\
\texttt{doggo@ieee.org}
\And
Yue Guo\thanks{Corresponding author.} \\
School of Information Sciences \\
University of Illinois Urbana-Champaign \\
Champaign, IL, USA \\
\texttt{yueg@illinois.edu}
}
\iclrfinalcopy

\begin{document}
\maketitle
\begin{abstract}
Diagnosing cognitive impairment requires choosing which neuropsychological tests to administer from an incomplete visit record while limiting patient burden. Magnetic resonance imaging (MRI), positron emission tomography (PET), and cerebrospinal fluid (CSF) biomarkers are recorded for a subset of participants in longitudinal research cohorts, yet cost, invasiveness, and clinical guidelines make them unavailable when cognitive tests are selected. Existing diagnostic classifiers predict labels from tests already given without selecting the next test, whereas active feature acquisition policies learn only from measurements that remain requestable at deployment. We present \framework, a two-stage framework that uses training-only multimodal records to supervise clinical-only diagnosis and sequential test selection. First, feature distillation with modality dropout transfers multimodal current-state and temporal representations into a clinical diagnostic predictor. Second, a cross-fitted privileged value teacher estimates how much each candidate test reduces that frozen clinical predictor's Brier loss, mixing excluded-participant teacher predictions with observed gains while keeping raw targets when richer observations are absent. On National Alzheimer's Coordinating Center (NACC) recorded visit diagnoses, clinical-only \framework reaches 90.1\% accuracy and outperforms an identical architecture trained without multimodal transfer by 2.8 percentage points. In retrospective NACC test-acquisition replay and a controlled simulator, privileged gain supervision lowers test-ranking error and reduces diagnostic loss across test budgets relative to direct gain regression, matched history-only value distillation, and reinforcement-learning selectors.
\end{abstract}

\section{Introduction}
\label{sec:introduction}

Diagnosing cognitive impairment requires deciding which neuropsychological tests to administer and when to stop testing. A full evaluation takes several hours \citep{schroeder2019neuropsychological}, limiting routine screening in primary care, where an estimated 92\% of expected mild cognitive impairment (MCI) cases go undiagnosed \citep{liu2024detection}. Omitting an informative test carries the opposite cost because early deficits appear in different domains across dementia etiologies: memory loss often appears first in Alzheimer's disease, attention and visuoperceptual deficits can dominate early Lewy body dementia, and executive dysfunction with relatively spared memory characterizes behavioral variant frontotemporal dementia \citep{albert2011mci,mckhann2011diagnosis,mckeith2017diagnosis,rascovsky2011sensitivity}. For a patient entering a visit with a two-year-old memory score and normal orientation, delayed verbal recall may separate early Alzheimer's disease from normal aging, whereas trail-making may clarify suspected executive decline. Each revealed score changes which remaining test is informative.

Existing methods address only half of this problem on retrospective cohorts. Multimodal dementia classifiers handle missing inputs and predict diagnostic categories after testing is complete \citep{wang2020incomplete,xue2024ai}, yet they do not estimate which unadministered test would reduce diagnostic error. Imitating historical test orders fails because routine ratings appear at nearly every research visit while decisive memory or screening tests are rarely prioritized. Active feature acquisition and reinforcement-learning selectors instead choose tests sequentially to trade prediction loss against test cost \citep{shim2018joint,covert2023dynamic,gadgil2024conditional,valancius2024aco,meng2025towards,drissi2025efficient,li2026aqs}, yet they train only on features observable or requestable at deployment. Research cohorts such as the National Alzheimer's Coordinating Center (NACC) Uniform Data Set record MRI, amyloid PET, and cerebrospinal fluid (CSF) biomarkers asynchronously for a subset of visits \citep{weintraub2018uds3,naccimaging2026}, whereas clinical guidelines reserve PET and CSF until after cognitive testing because of cost and invasiveness \citep{johnson2013appropriate,hansson2022appropriate,atri2025detecd}. Whether such training-only modalities can teach a clinical-only policy to choose better cognitive tests remains open.

Improving diagnostic features alone does not answer which test to request next. A multimodal teacher and a clinical-only predictor have different uncertainties, because when PET or CSF already resolves pathology for the teacher, an extra memory test reduces the teacher's loss by almost nothing even when that test is decisive for the clinical predictor. Privileged supervision for test acquisition must therefore predict the loss reduction of the deployed clinical predictor.

\begin{figure}[t]
\centering
\includegraphics[width=\linewidth]{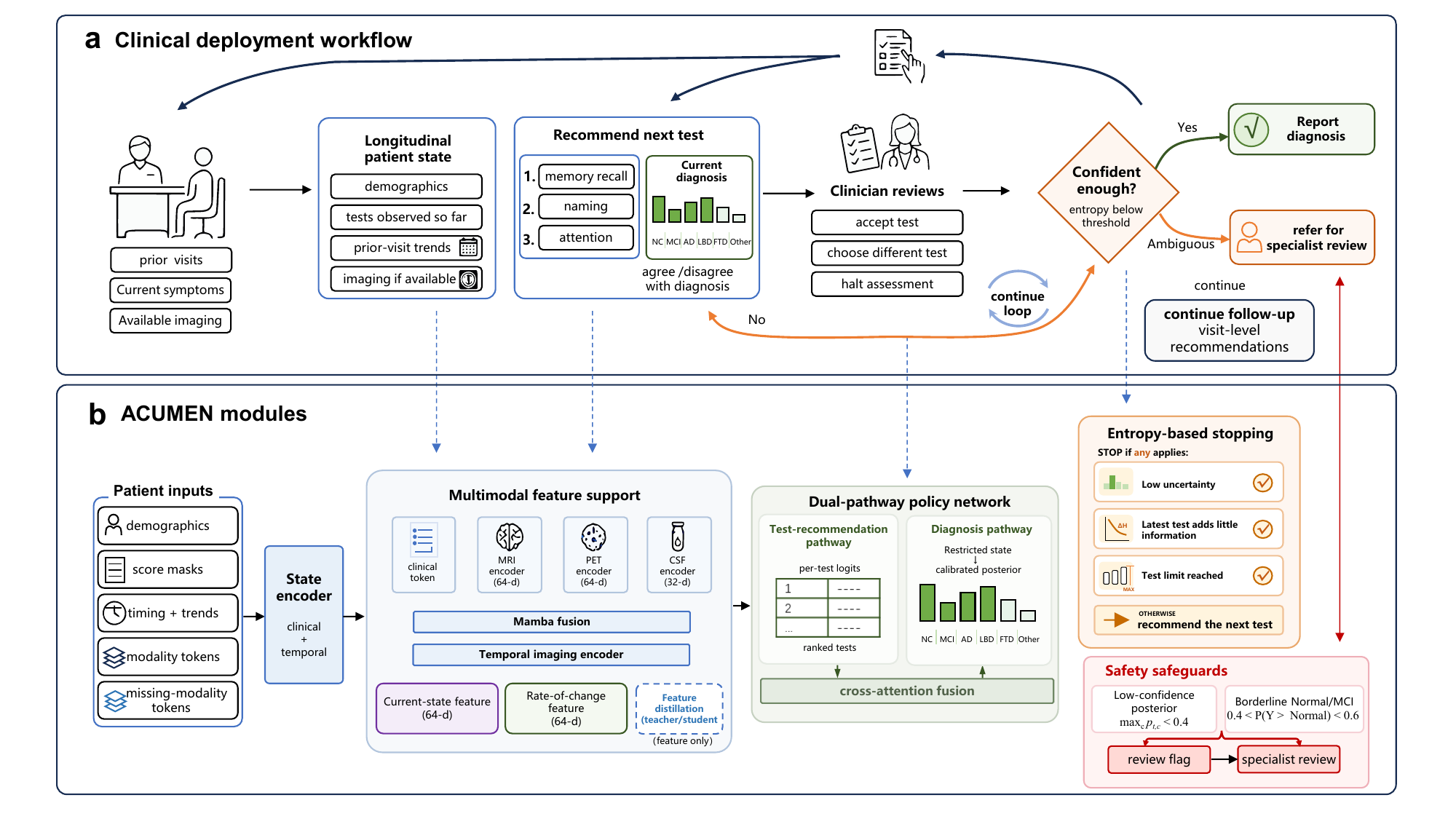}
\caption{\framework distills longitudinal multimodal representations into clinical pathways for diagnosis and sequential test selection. Panel (a) shows the clinical workflow and panel (b) shows the two-stage architecture evaluated on diagnostic transfer (Sections~\ref{sec:eval_diagnosis} and~\ref{sec:eval_shifts}) and test acquisition (Sections~\ref{sec:eval_acquisition} and~\ref{sec:eval_simulator}). Entropy, calibration, and clinician-review blocks illustrate broader workflow options outside our computational evaluation, which stops when no legal test has positive estimated net utility.}
\label{fig:acumen}
\end{figure}

Based on this observation, we introduce \framework, a two-stage framework that transfers longitudinal multimodal information into clinical-only diagnosis and sequential test selection (Figure~\ref{fig:acumen}). Stage~1 encodes asynchronous MRI, PET, and CSF measurements into current-state and temporal representations and distills them into a clinical diagnostic predictor under modality dropout. Stage~2 freezes that clinical predictor and computes the exact Brier-loss reduction of revealing each legal test on complete-battery visits. Unlike DIME \citep{gadgil2024conditional}, which jointly trains predictor and value networks without privileged modalities, and unlike privileged-feature distillation for static ranking \citep{yang2022privileged}, \framework trains a participant-cross-fitted value teacher on longitudinal multimodal descriptors to estimate the frozen clinical predictor's one-step gain. The clinical-only student learns from a mixture of observed gains and excluded-participant teacher predictions while keeping raw gains when richer observations are absent.

Our analysis shows that an ideal privileged teacher preserves the frozen predictor's conditional mean gain while reducing target variance, whereas an ideal history-only teacher has the same conditional mean, making any advantage of multimodal descriptors a finite-sample effect that must beat a matched history-only teacher. An orthogonal decomposition separates between-test contrast error, which governs test ranking, from a shared offset that affects only stopping. Experiments on NACC and a controlled simulator establish two main findings:
\begin{itemize}
\item \textbf{Multimodal diagnostic transfer (Sections~\ref{sec:eval_diagnosis} and~\ref{sec:eval_shifts}):} On six-category recorded visit diagnoses, \framework reaches 93.2\% accuracy with full multimodal input and 90.1\% with clinical inputs alone, outperforming a clinical multilayer perceptron by 3.9 percentage points, retrained \citet{xue2024ai} by 2.6 points, and an identical clinical-only \framework architecture by 2.8 points, with consistent gains across distribution shifts and pre-conversion visits.
\item \textbf{Privileged gain supervision for test selection (Sections~\ref{sec:eval_acquisition} and~\ref{sec:eval_simulator}):} On complete C2-battery test visits, privileged current-state and change supervision lowers test-ranking error and reduces four-test normalized Brier loss to 0.134, outperforming direct gain regression (0.170), history-only distillation (0.157), nongreedy AACO (0.150), and a deep Q-network (0.153). Controlled simulations confirm larger gains in smaller cohorts and zero effect when the privileged signal is uninformative.
\end{itemize}

\section{Problem formulation and related work}
\label{sec:setting}

\paragraph{Sequential acquisition with training-only modalities.}
For an episode at visit $v$, a learner sequentially requests actions from a finite library $\mathcal A$ before predicting a category $Y_v\in\{1,\ldots,C\}$. After $k$ acquisitions, the permitted history is
\begin{equation}
 h_{vk}=\bigl(B_v,V_v,(a_j,X_{va_j})_{j=1}^{k}\bigr),
 \label{eq:history}
\end{equation}
where $B_v$ stores pre-visit history, $V_v$ holds auxiliary modalities present before testing begins, and action $a\in\mathcal A$ reveals a predefined measurement bundle $X_{va}$ at cost $c_a\geq 0$. At each step, the policy chooses a feasible action from $\mathcal L(h_{vk})$ respecting prerequisites and budget, or selects STOP and outputs $q_\theta(h_{vk})\in\Delta^{C-1}$. During training, some episodes also include richer observations $W_v$ acquired by the visit cutoff. These training-only modalities supervise representation and value learning, whereas restricted clinical-only deployment sets $V_v=\varnothing$ and never accesses $W_v$. Any sequential testing problem with costed action bundles, complete-action training episodes, and partial training-only modalities fits this formulation once its actions, prerequisites, predictor, and encoders are specified.

\paragraph{Adaptive cognitive assessment and replay scope.}
In cognitive assessment, $Y_v$ is the six-category diagnosis recorded at visit $v$ (Table~\ref{tab:patient_state}). Revealing test $a$ unmasks only its current-visit scores and updates coverage summaries while keeping prior history $B_v$ fixed. Binary masks and fixed padding distinguish a standardized score of zero from an unadministered test, and measurement ages separate older scores from current results. Diagnosis codes, label-derived features, future visits, and unrevealed current scores never enter either pathway, and MRI, PET, and CSF lie outside $\mathcal A$. For a version-specific library $\mathcal A$, acquisition training and replay use visits with valid stored scores for every action in $\mathcal A$ under a participant-balanced law $P_{\mathcal A}$ (Appendix~\ref{app:acumen_details}). Historical storage masks remain offline evaluator information. Appendix~\ref{app:retrospective_limits} derives partial-identification and sensitivity bounds for incomplete observational records \citep{manski2003partial,vonkleist2023static,vonkleist2025timevarying}.

\begin{table}[t]
\centering
\footnotesize
\caption{Patient state blocks available to the learner ($V_v=\varnothing$ in primary clinical-only deployment).}
\label{tab:patient_state}
\renewcommand{\arraystretch}{1.12}\setlength{\tabcolsep}{5pt}
\begin{tabular}{@{}p{0.15\linewidth}|p{0.56\linewidth}|p{0.22\linewidth}@{}}
\tabtop
\rowcolor{tabhead}
\textbf{State block} & \textbf{Permitted information} & \textbf{Within-visit update} \\
\tabmid
History $B_v$ & Demographics, prior test values, means, linear trends, counts, measurement ages, and visit spacing & Fixed during visit \\
\rowcolor{tabzebra}Current scores & Revealed normalized scores, binary reveal masks, and battery coverage summaries & Updated per test \\
Modalities $V_v$ & Pre-existing MRI, PET, or CSF features with availability masks and measurement ages & Fixed at visit start \\
\tabbot
\end{tabular}
\end{table}

\paragraph{Related work.}
Multimodal dementia classifiers predict etiology from incomplete clinical, imaging, and biomarker records \citep{wang2020incomplete,xue2024ai}, and longitudinal or privileged-history distillation transfers temporal imaging features to restricted predictors \citep{lopezpaz2016unifying,ouyang2022neighborhood,karimian2026history}, yet neither selects the next test. Active feature acquisition chooses features sequentially via reinforcement learning, surrogates, conditional mutual information, or nongreedy oracles \citep{shim2018joint,kachuee2019opportunistic,yoon2019asac,li2021active,covert2023dynamic,gadgil2024conditional,valancius2024aco,guney2025ranking}. Recent cognitive and clinical systems order tests with deep Q-networks \citep{meng2025towards,drissi2025efficient}, decouple item selection from stopping \citep{li2026aqs}, or plan across future visits \citep{dinh2026nocta,qu2026react}, learning solely from test-time-observable features. \framework combines privileged-feature distillation \citep{yang2022privileged} with DIME's loss-reduction target \citep{gadgil2024conditional}: unlike multi-step asymmetric critics \citep{ebi2026informed,venkatraman2026critique}, our privileged teacher predicts the one-step Brier gain of a frozen clinical predictor from asynchronous multimodal descriptors.

\section{\framework: multimodal representation transfer and gain supervision}
\label{sec:method}

\framework separates diagnostic representation transfer (Stage~1, Sections~\ref{sec:represent} and~\ref{sec:transfer}) from sequential test-value supervision (Stage~2, Sections~\ref{sec:gain} and~\ref{sec:select}), followed by our finite-sample and error-decomposition analysis (Section~\ref{sec:analysis}). Appendices~\ref{app:multimodal_foundation} and~\ref{app:acumen_details} provide full specifications.

\subsection{Representing asynchronous modalities and clinical history}
\label{sec:represent}

Interpreting a cognitive test score requires distinguishing a low measured score from an unrequested test and a stable deficit from recent decline. The clinical state vector combines demographics, current-visit scores with binary reveal masks, and per-test historical means, latest values, trends, counts, and elapsed measurement ages (Appendix Table~\ref{tab:inherited_patient_state}). When neuroimaging or fluid biomarkers exist, modality-specific encoders process 89 normalized regional MRI volumes via a Mamba regional encoder, 19 regional PET uptake ratios via a feedforward bottleneck, and 7 CSF biomarkers plus 4 assay flags via an assay-aware MLP (Appendix Table~\ref{tab:inherited_modality_encoders}). After projection to width 128 with modality-type embeddings, a two-block Mamba stack \citep{gu2023mamba} fuses clinical, MRI, PET, and CSF tokens, replacing any absent modality with a learned missing-modality token and availability flag rather than zero-filled values.

A gated four-expert temporal displacement module maps time-indexed multimodal encodings and inter-scan intervals into a 64-dimensional current-state vector $r^{\mathrm{cur}}$ and a 64-dimensional temporal vector $r^{\mathrm{temp}}$ (Appendix~\ref{app:multimodal_foundation}), preserving per-modality timestamps relative to the visit cutoff. When a patient starts a visit with a two-year-old memory score and no current tests, all current channels start masked while $B_v$ supplies the dated baseline. Revealing immediate verbal recall unmasks only that score, updates diagnostic probabilities, and unlocks delayed verbal recall without exposing unrequested tests.

\subsection{Distilling features into decoupled clinical pathways}
\label{sec:transfer}

Stage~1 trains projected clinical representations to match the multimodal teacher's $[r^{\mathrm{cur}},r^{\mathrm{temp}}]$ vectors while applying modality dropout ($p=0.3$), forcing the clinical pathway to preserve accuracy when imaging tokens are replaced by missing-modality tokens \citep{wang2020incomplete}. Diagnosis and test selection use separate clinical encoders because imitating routine administration fails to measure diagnostic value: on 15,268 held-out NACC transitions, an administration-imitation head attains 0.957 Precision@3 by recommending Clinical Dementia Rating (CDR) Global and Sum of Boxes on every visit while recommending a memory test only 67 times and never recommending MMSE or MoCA (Appendix~\ref{app:recommendation_imitation}).

For diagnosis ($r=y$) and test utility ($r=u$), disjoint clinical encoders map permitted history $h$ to current and temporal segments $z_r^{\mathrm{cur}}(h),z_r^\delta(h)$ and an unconstrained clinical context vector $c_r(h)$:
\begin{equation}
 q_\theta(h)=\operatorname{softmax}f_y\bigl(z_y^{\mathrm{cur}}(h),z_y^\delta(h),c_y(h)\bigr),
 \qquad
 g_\phi(h,a)=f_u\bigl(z_u^{\mathrm{cur}}(h),z_u^\delta(h),c_u(h),a\bigr).
 \label{eq:student_pathways}
\end{equation}
Projections of $z_r^{\mathrm{cur}}$ and $z_r^\delta$ match teacher features, whereas $c_r(h)$ bypasses feature matching to retain test-specific clinical context, and disjoint parameters $\theta,\phi$ keep acquisition updates from altering $q_\theta$.

For Stage~2 supervision, a frozen 64-dimensional multimodal encoder $F$ fitted without diagnostic labels on predictor-fitting participants encodes the latest pre-cutoff multimodal observation $W_1$ at $\tau_1$ as $z_T^{\mathrm{cur}}=F(W_1)$ (Appendix~\ref{app:acumen_details}). When an earlier observation $W_0$ at $\tau_0<\tau_1$ shares a nonempty modality subset $M$ beyond a minimum interval, encoding both on $M$ defines an observed rate-of-change target
\begin{equation}
 z_T^\delta=
 \frac{F(W_1^M)-F(W_0^M)}{\Delta\tau},
 \qquad \Delta\tau=\tau_1-\tau_0>0.
 \label{eq:teacher_change}
\end{equation}
Matching $M$ across endpoints prevents modality-availability changes from mimicking progression, validity masks separate single-scan visits from zero-change pairs, and the auxiliary loss $\mathcal L_{\mathrm{feat}}$ averages masked squared projection error across valid current and change targets.

\subsection{Privileged value supervision for a frozen clinical predictor}
\label{sec:gain}

Stage~2 freezes the Stage~1 clinical predictor $q_\theta$ so test valuation targets a fixed deployed classifier. On complete-library prefix $h_i$ with visit label $Y_i$ and legal test $a\in\mathcal L(h_i)$, let $h_i\oplus(a,X_{ia})$ append the revealed scores and recompute dependent coverage features. Under normalized multiclass Brier loss $\ell(p,Y)=\tfrac12\|p-e_Y\|_2^2\in[0,1]$ with one-hot label $e_Y$, the realized one-step diagnostic gain is
\begin{equation}
 d_{i,a}=\ell\bigl(q_\theta(h_i),Y_i\bigr)
 -\ell\bigl(q_\theta(h_i\oplus(a,X_{ia})),Y_i\bigr)\in[-1,1].
 \label{eq:gain_target}
\end{equation}
Both predictions query the same clinical-only $q_\theta$, while $Y_i$ and $X_{ia}$ are used only offline during training.

\begin{figure}[t]
\centering
\includegraphics[width=\linewidth]{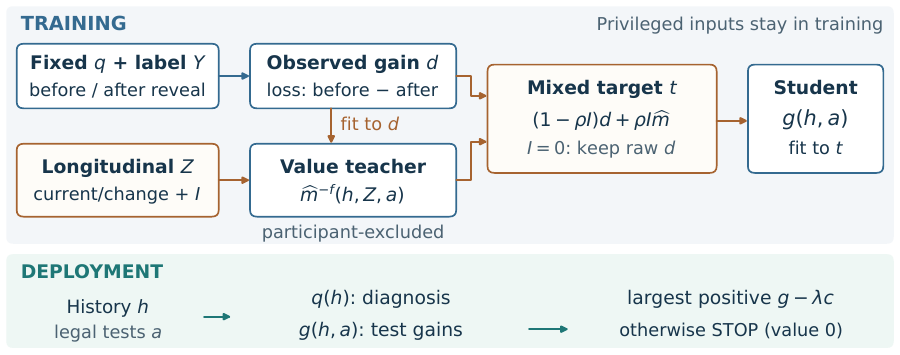}
\caption{Privileged gain supervision. Raw gains $d$ and the privileged teacher $\widehat m^{-f}$ both estimate the Brier-loss reduction of the frozen clinical predictor $q_\theta$ across participant-disjoint cross-fitting folds. Weight $\rho$ mixes teacher and raw targets when multimodal descriptors exist ($I=1$) and keeps raw gains otherwise ($I=0$). Deployment queries only $q_\theta$ and $g_\phi$ on permitted clinical history $h$.}
\label{fig:value_supervision}
\end{figure}

Regressing directly onto $d_{i,a}$ adapts DIME \citep{gadgil2024conditional} to a frozen predictor, yet realized single-episode gains carry high outcome variance given $h_i$ alone. Let $Z_i$ collect available multimodal descriptors $(z_{T,i}^{\mathrm{cur}},z_{T,i}^\delta)$, validity and modality masks, $\Delta\tau_i$, and measurement ages, with availability indicator $I_i\in\{0,1\}$. A privileged teacher $m(h_i,Z_i,a)$ predicts $d_{i,a}$ from $(h_i,Z_i,a)$. Partitioning value-fitting participants randomly into five folds with all visits and prefixes of participant $p$ held in fold $f(i)$, the out-of-fold teacher $\widehat m^{-f(i)}$ (fitted and selected without fold $f(i)$ on $I=1$ cases and clipped to $[-1,1]$) defines the mixed target
\begin{equation}
 t_{i,a}=d_{i,a}+\rho I_i
 \bigl(\widehat m^{-f(i)}(h_i,Z_i,a)-d_{i,a}\bigr),
 \qquad 0\leq\rho\leq 1.
 \label{eq:mixed_target}
\end{equation}
Episodes without privileged descriptors ($I_i=0$) retain $t_{i,a}=d_{i,a}$ and their original population weights. The clinical-only student $g_\phi(h,a)$ minimizes
\begin{equation}
 \mathcal L_{\mathrm{acq}}
 =\mathbb E_{i,a}\bigl[\bigl(g_\phi(h_i,a)-t_{i,a}\bigr)^2\bigr]
 +\beta\,\mathcal L_{\mathrm{feat}},
 \qquad \beta\geq 0,
 \label{eq:acquisition_loss}
\end{equation}
over participant-balanced episodes from $P_{\mathcal A}$ and uniform nonanticipating legal prefixes (Figure~\ref{fig:value_supervision}). For fixed teacher targets, this mixed-target squared error has identical student gradients to the $(1-\rho I_i)$ and $\rho I_i$ weighted data-and-teacher loss of privileged-feature distillation \citep{yang2022privileged} (Appendix~\ref{app:loss_equivalence}).

\subsection{Sequential test selection and stopping at deployment}
\label{sec:select}

At deployment, the target one-step net utility of $a\in\mathcal L(h)$ with cost weight $\lambda\geq 0$ is
\begin{equation}
 u_q^{\mathcal A}(h,a)=
 \mathbb E_{P_{\mathcal A}}\!\left[
 \ell\bigl(q_\theta(h),Y\bigr)-\ell\bigl(q_\theta(h\oplus(a,X_a)),Y\bigr)
 \mid h,a\right]-\lambda c_a.
 \label{eq:true_utility}
\end{equation}
Assigning STOP utility zero and estimating test utility by $\widehat u(h,a)=g_\phi(h,a)-\lambda c_a$, the policy acquires the highest positive legal action (using a fixed tie order), reveals its scores, and updates $h$ and $q_\theta(h)$ until no legal action has positive estimated net utility, no feasible action remains, or the test cap is reached. Partitions $D_{\mathrm{fit}}$, $D_{\mathrm{value}}$, $D_{\mathrm{val}}$, and $D_{\mathrm{test}}$ are strictly participant-disjoint.

\subsection{Analytical properties of privileged gain supervision}
\label{sec:analysis}

Three analytical results connect Equation~\eqref{eq:mixed_target} to finite-sample estimation, test ranking, and stopping (full proofs and counterexamples in Appendix~\ref{app:decision_proofs}).

\paragraph{Mean preservation and finite-teacher bias.}
Fix $q_\theta$, $P_{\mathcal A}$, and the nonanticipating prefix-action sampler. For a sampled history-action pair $G=(H,A)$ with realized gain $D$ and conditional mean $\mu(G)=\mathbb E[D\mid G]$, the ideal privileged teacher $m^\star(G,Z)=\mathbb E[D\mid G,Z]$ (with $I\in Z$) gives an ideal mixed target $T_\rho=D+\rho I(m^\star-D)$ satisfying
\begin{equation}
 \mathbb E[T_\rho\mid G]=\mu(G),
 \label{eq:target_mean}
\end{equation}
while reducing conditional target variance by $\rho(2-\rho)\mathbb E[I\operatorname{Var}(D\mid G,Z)\mid G]$ whenever $\rho>0$ and residual variance is positive on $I=1$ (Proposition~\ref{prop:privileged_target}), without requiring $I$ to be missing at random. An out-of-fold teacher $\widehat m=m^\star+e$ introduces conditional bias
\begin{equation}
 \mathbb E[\widehat T_\rho\mid G]-\mu(G)
 =\rho\,\mathbb E[Ie\mid G],
 \label{eq:teacher_bias}
\end{equation}
trading raw-gain variance against teacher error (Proposition~\ref{prop:finite_teacher}). Because an ideal history-only teacher $\mathbb E[D\mid G]$ also equals $\mu(G)$, any benefit of multimodal descriptors is a finite-sample learnability effect that must beat a matched history-only teacher and should be largest in smaller cohorts. Moreover, supervising with a richer classifier's own gain instead of $q_\theta$'s gain can assign negative net value to a test with strictly positive clinical net value (Proposition~\ref{prop:student_relative_value}).

\paragraph{Decomposing test ranking from stopping.}
At a held-out history $h$ with $J\geq 2$ legal tests, stack realized gains $\mathbf D_h$, predictions $\mathbf g_h$, and residuals $\mathbf e_h=\mathbf g_h-\mathbf D_h$ with mean $\bar e_h=\mathbf 1^{\mathsf T}\mathbf e_h/J$ and centering matrix $\mathbf C_h=\mathbf I_J-\mathbf 1\mathbf 1^{\mathsf T}/J$. Orthogonality yields
\begin{equation}
 \tfrac1J\|\mathbf e_h\|_2^2
 =\bar e_h^2+\tfrac1J\|\mathbf C_h\mathbf e_h\|_2^2
 =E_{\mathrm{offset}}(h)+E_{\mathrm{contrast}}(h).
 \label{eq:gain_error_components}
\end{equation}
A shared shift across tests changes $E_{\mathrm{offset}}(h)$ and alters comparison against STOP without changing test orderings, whereas $E_{\mathrm{contrast}}(h)$ measures relative ranking error and cancels shared outcome noise in paired model comparisons (Equation~\eqref{eq:contrast_risk}). Uniform utility error $\varepsilon+\rho\eta$ bounds one-step regret by $2(\varepsilon+\rho\eta)$ (Proposition~\ref{prop:utility_stability}), though greedy one-step selection still cannot solve purely complementary exclusive-OR test pairs (Appendix~\ref{app:decision_proofs}).

\section{Experiments}
\label{sec:evaluation}

We evaluate Stage~1 diagnostic transfer (Sections~\ref{sec:eval_diagnosis} and~\ref{sec:eval_shifts}) and Stage~2 privileged gain supervision for sequential test selection (Sections~\ref{sec:eval_acquisition} and~\ref{sec:eval_simulator}). From 205,908 NACC Uniform Data Set visits across 55,004 participants (37,633 longitudinal, with MRI, PET, and CSF at 33\%, 15\%, 22\%, and jointly 8\% of visits), excluding 12,246 visits outside the six diagnostic categories and 6,342 visits failing basic eligibility leaves 187,320 visits across 50,120 participants (Appendix Table~\ref{tab:cohort_flow}). Each visit's target is its recorded six-category diagnosis: Normal, MCI, Alzheimer's disease (AD), Lewy body dementia (LBD), frontotemporal dementia (FTD), or Other Dementia. Participants are split 70/10/20 stratified by final diagnosis into 35,084 training (130,996 visits), 5,012 validation (18,842 visits), and 10,024 test participants (37,482 visits). All 95\% confidence intervals use 2,000 participant-level bootstrap resamples.

\subsection{Diagnostic performance and matched attribution controls}
\label{sec:eval_diagnosis}

To compare multimodal and clinical-only inference without case-mix confounding, Table~\ref{tab:inherited_validation} scores all diagnostic models on the common 2,999 test visits from 2,463 participants where MRI, PET, and CSF are all recorded (8.0\% of test visits, Appendix Table~\ref{tab:condition_accounting}). Baselines include single-modality regional MLPs, early concatenation, late probability averaging, a four-block width-256 Perceiver, a CLIP-Medical linear probe, and the multimodal dementia transformer of \citet{xue2024ai} retrained on our partitions with identical clinical and regional inputs (Appendix Table~\ref{tab:model_configurations}). Two five-seed controls share the exact 1.84M-parameter \framework architecture and 32-trial tuning budget: Control~C1 trains only on clinical inputs with missing tokens and zero transfer weight, and Control~C2 trains with MRI, PET, and CSF under dropout ($p=0.3$) with zero feature-transfer loss weight.

\begin{table}[t]
\centering
\footnotesize
\caption{Six-category recorded visit-diagnosis classification on the common 2,999 complete-modality NACC test visits (2,463 participants, visit-weighted five-run means and 95\% participant-bootstrap CIs). Subscripts give changes from the clinical MLP. Both \framework rows evaluate one trained checkpoint.}
\label{tab:inherited_validation}
\renewcommand{\arraystretch}{1.10}\setlength{\tabcolsep}{5pt}
\resizebox{\linewidth}{!}{%
\begin{tabular}{@{}l|ccc@{}}
\tabtop
\rowcolor{tabhead}
\textbf{Diagnostic model} & \textbf{Accuracy (\%) [95\% CI]} & \textbf{Macro $\boldsymbol{F_1}$} & \textbf{AUROC} \\
\tabmid
Clinical-only MLP (88 channels) & 86.2 [84.8, 87.6] & 0.71 & 0.91 \\
\rowcolor{tabzebra}Control C1: \framework architecture, clinical only & 87.3\up{1.1} [85.9, 88.7] & 0.73\up{0.02} & 0.92\up{0.01} \\
Control C2: \framework multimodal dropout, no feature loss & 88.6\up{2.4} [87.3, 89.9] & 0.76\up{0.05} & 0.94\up{0.03} \\
\rowcolor{tabzebra}\citet{xue2024ai}, retrained, clinical inputs only & 87.5\up{1.3} [86.1, 88.9] & 0.74\up{0.03} & 0.93\up{0.02} \\
\hline
MRI-only regional MLP & 78.4\dn{7.8} [76.7, 80.1] & 0.58\dn{0.13} & 0.84\dn{0.07} \\
\rowcolor{tabzebra}PET-only regional MLP & 75.1\dn{11.1} [73.3, 76.9] & 0.52\dn{0.19} & 0.82\dn{0.09} \\
Early fusion, concatenation MLP & 87.8\up{1.6} [86.4, 89.2] & 0.74\up{0.03} & 0.92\up{0.01} \\
\rowcolor{tabzebra}Late fusion, probability averaging & 88.1\up{1.9} [86.8, 89.4] & 0.75\up{0.04} & 0.93\up{0.02} \\
CLIP-Medical linear probe & 89.1\up{2.9} [87.8, 90.4] & 0.76\up{0.05} & 0.93\up{0.02} \\
\rowcolor{tabzebra}Attention fusion, Perceiver & 89.4\up{3.2} [88.1, 90.7] & 0.78\up{0.07} & 0.94\up{0.03} \\
\citet{xue2024ai}, retrained, full multimodal input & 90.8\up{4.6} [89.6, 92.0] & 0.80\up{0.09} & 0.95\up{0.04} \\
\hline
\rowcolor{tabclin}\textbf{\framework}, clinical inputs only & \underline{90.1}\up{3.9} [88.9, 91.3] & \underline{0.79}\up{0.08} & \underline{0.95}\up{0.04} \\
\rowcolor{tabours}\textbf{\framework}, full multimodal input & \textbf{93.2}\up{7.0} [92.2, 94.2] & \textbf{0.84}\up{0.13} & \textbf{0.97}\up{0.06} \\
\tabbot
\end{tabular}%
}
\end{table}

With MRI, PET, and CSF present, \framework reaches 93.2\% accuracy, 0.84 macro $F_1$, and 0.97 AUROC (Table~\ref{tab:inherited_validation}), beating the Perceiver by 3.8 points [3.0, 4.6] and full-input \citet{xue2024ai} by 2.4 points. With all three modalities withheld at inference, the same model reaches 90.1\% visit-weighted accuracy (89.7\% [88.3, 91.1] participant-weighted, Appendix Table~\ref{tab:diagnostic_uncertainty}), exceeding the clinical MLP by a paired 3.9 points [3.0, 4.8] and clinical-only \citet{xue2024ai} by 2.6 points. Relative to architecture-matched Control~C1 (87.3\%), multimodal supervision adds 2.8 points [1.7, 3.9]: joint multimodal dropout training adds 1.3 points [0.2, 2.4] (C2 versus C1), and current-state and temporal feature matching adds a further 1.5 points (\framework versus C2, Appendix Table~\ref{tab:matched_controls}).

\subsection{Modality availability, distribution shifts, and pre-conversion flags}
\label{sec:eval_shifts}

\begin{figure}[t]
\centering
\includegraphics[width=\linewidth]{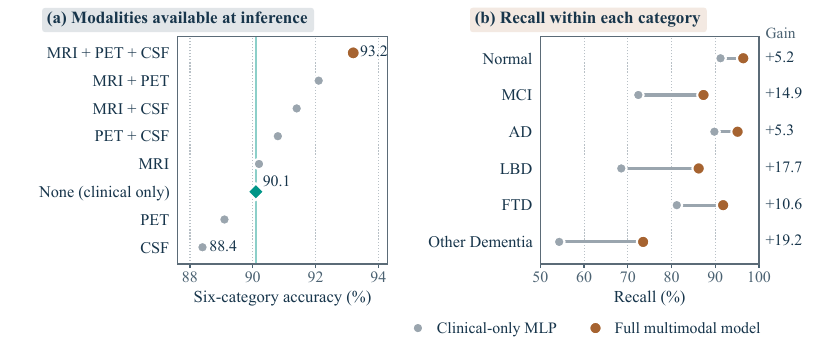}
\caption{Diagnostic behavior on the common 2,999-visit NACC test set. (a) Accuracy of one trained \framework model across all eight subsets of MRI, PET, and CSF at inference (orange: full input, teal diamond: clinical only, gray: partial subsets). (b) Per-category recall for the clinical MLP (gray) and full \framework (orange), with largest gains where baseline recall is lowest (Appendix~\ref{app:inherited_results}).}
\label{fig:diagnostic_results}
\end{figure}

Modality dropout ($p=0.3$) trades 0.6 points of full-input accuracy (93.8\% to 93.2\%) for a 4.9-point clinical-only gain (85.2\% to 90.1\%), shrinking the full-to-clinical gap from 8.6 to 3.1 points [2.4, 3.8] (Appendix Table~\ref{tab:inherited_dropout}). Across all eight modality subsets on the 2,999 complete visits (Figure~\ref{fig:diagnostic_results}), adding MRI never lowers accuracy, whereas PET or CSF alone dips slightly below clinical-only inference unless paired with another modality. Recall gains concentrate in the hardest categories: +19.2 points in Other Dementia (54.3\% to 73.5\%), +17.7 in LBD, and +14.9 in MCI. Removing pathway isolation or replacing feature transfer with response distillation lowers full-input accuracy by 1.4 and 2.6 points (Appendix Table~\ref{tab:inherited_ablations}).

Across all 37,482 test visits (10,024 participants) under natural modality availability, clinical-only \framework reaches 89.7\% versus 85.8\% for the MLP, and including naturally recorded modalities reaches 90.3\% (+0.6 points [0.2, 1.1], Appendix Table~\ref{tab:natural_availability}). Retraining under three within-NACC shifts preserves positive clinical-only transfer over the MLP (Appendix Table~\ref{tab:distribution_shift}): 87.4\% versus 84.0\% (+3.4 points [2.2, 4.6]) across five held-out research-center folds (50,120 participants), 84.8\% versus 81.7\% (+3.1 points [2.3, 3.9]) from C1 to C2 batteries, and 87.0\% versus 83.5\% (+3.5 points [2.8, 4.2]) from earlier to later enrollment, with consistent 4-point margins across demographic subgroups (Appendix Table~\ref{tab:subgroups}). One visit before first recorded diagnostic conversion (Appendix Table~\ref{tab:conversion_lead_time}), clinical-only \framework flags 32.4\% versus 25.0\% of Normal-to-MCI converters ($n=148$, median lead 1.8 years, stable Normal false alarms 4.6\% versus 4.1\%), 43.2\% versus 34.1\% of MCI-to-AD converters ($n=132$, lead 2.1 years), and 40.7\% versus 32.5\% of MCI-to-dementia converters ($n=246$, lead 2.0 years, stable MCI false alarms 9.6\% versus 8.9\%).

\subsection{Privileged gain supervision for cognitive-test acquisition}
\label{sec:eval_acquisition}

We evaluate Stage~2 acquisition on the 13-action UDS v3 C2 battery (Appendix Table~\ref{tab:evaluation_actions}), omitting diagnosis-derived features and CDR summaries, enforcing recall and Benson prerequisites, and setting $c_a=1$ and $\lambda=0.005$ Brier units per test. Predictor $q_\theta$ and encoder $F$ are fitted on 24,860 predictor-fitting participants (90,800 visits) and frozen. Value learning, selection, and replay use complete-C2 visits weighted equally per participant across disjoint value-fitting (1,284 participants, 2,520 visits), validation (642 participants, 1,260 visits), and test splits (1,284 participants, 2,520 visits, 55.0\% with privileged descriptors and 22.6\% with paired scans, Appendix Table~\ref{tab:acquisition_population}). We compare six matched learners sharing $q_\theta$ against random and learned static orders, a double dueling deep Q-network (DQN) \citep{meng2025towards}, nongreedy AACO \citep{valancius2024aco}, and jointly trained DIME \citep{gadgil2024conditional} (Appendix~\ref{app:evaluation_details}).

\begin{table}[t]
\centering
\footnotesize
\caption{Cognitive-test acquisition on 2,520 complete C2 test visits from 1,284 participants (participant-weighted). Left: contrast error and forced one-step net gain ($\times 10^3$) on shared prefixes. Middle: Brier loss at 4 tests and Brier area over 0 to 8 tests without stopping. Right: mean tests, terminal Brier, and objective ($\text{Brier}+0.005\times\text{tests}$, cap 8) with stopping. Every row except joint DIME uses the frozen $q_\theta$.}
\label{tab:acquisition_main}
\renewcommand{\arraystretch}{1.08}\setlength{\tabcolsep}{4pt}
\resizebox{\linewidth}{!}{%
\begin{tabular}{@{}l|cc|cc|ccc@{}}
\tabtop
\rowcolor{tabhead}
\textbf{Acquisition policy} & \textbf{Contrast $\downarrow$} & \textbf{Net gain $\uparrow$} & \textbf{Brier@4 $\downarrow$} & \textbf{AUC$_{0\text{ to }8}$ $\downarrow$} & \textbf{Tests} & \textbf{Stop Brier $\downarrow$} & \textbf{Obj.\ $\downarrow$} \\
\tabmid
Random legal order & n/a & 4.0 & 0.189 & 1.601 & n/a & n/a & n/a \\
\rowcolor{tabzebra}Learned static order & n/a & 6.7 & 0.177 & 1.526 & n/a & n/a & n/a \\
DIME, joint predictor & n/a & n/a & 0.156 & 1.387 & 3.45 & 0.169 & 0.186 \\
\rowcolor{tabzebra}Deep Q-network & n/a & n/a & 0.153 & 1.364 & 3.60 & 0.164 & 0.182 \\
AACO, nongreedy & n/a & n/a & 0.150 & 1.344 & n/a & n/a & n/a \\
\hline
1. Direct gain regression & 26.4 & 7.6 & 0.170 & 1.477 & 3.05 & 0.192 & 0.207 \\
\rowcolor{tabzebra}2. Feature transfer + direct & 24.2 & 8.2 & 0.162 & 1.425 & 3.20 & 0.181 & 0.197 \\
3. History-only value teacher & 23.1 & 8.7 & 0.157 & 1.391 & 3.32 & 0.173 & 0.190 \\
\rowcolor{tabzebra}4. Privileged current-state & 21.4 & 9.5 & 0.142 & 1.311 & 3.70 & 0.153 & 0.171 \\
5. Privileged paired endpoints & 20.7 & 9.9 & \underline{0.138} & \underline{1.285} & 3.82 & \underline{0.147} & \underline{0.166} \\
\rowcolor{tabours}\textbf{6. Privileged current + change} & \textbf{20.1} & \textbf{10.3} & \textbf{0.134} & \textbf{1.251} & 3.95 & \textbf{0.139} & \textbf{0.159} \\
\hline
\rowcolor{tabclin}Complete 13-test battery & n/a & n/a & 0.096 & n/a & 13.00 & 0.096 & 0.161 \\
\tabbot
\end{tabular}%
}
\end{table}

\begin{figure}[t]
\centering
\includegraphics[width=\linewidth]{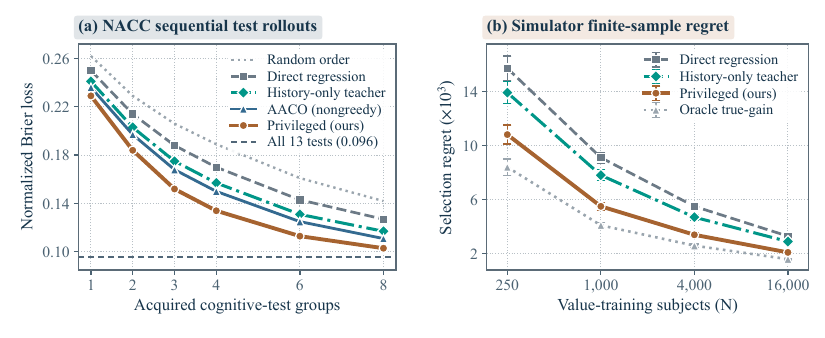}
\caption{Sequential test acquisition and simulator scaling. (a) Participant-weighted Brier loss across acquired C2 test groups on 2,520 NACC test visits. (b) Simulator one-step selection regret ($\times 10^3$, mean $\pm$ SE over 10 replications at $s=1$, $\pi=30\%$) across value-training sample sizes against exact expected gains.}
\label{fig:acquisition_results}
\end{figure}

Privileged gain supervision improves both test ranking and sequential rollouts (Table~\ref{tab:acquisition_main}, Figure~\ref{fig:acquisition_results}). Compared with direct regression, Learner~6 cuts contrast error from 26.4 to 20.1 ($-6.3$ [$-7.2$, $-5.4$] $\times 10^{-3}$), cuts offset error from 16.4 to 12.6, and raises forced selected-test net gain from 7.6 to 10.3 ($+2.7$ [$+2.1$, $+3.4$] $\times 10^{-3}$, Appendix Tables~\ref{tab:gain_diagnostics} and~\ref{tab:selection_stopping}). Two gate-matched controls isolate multimodal teacher inputs: Learner~4 cuts contrast error by 1.7 [0.9, 2.6] $\times 10^{-3}$ over gate-matched Learner~3, and restricting a history-only teacher to the exact 456 paired-scan participants yields contrast error 22.4 versus 20.1 for Learner~6 ($-2.3$ [$-3.2$, $-1.4$] $\times 10^{-3}$, net gain $+1.3$ [$+0.7$, $+1.9$], Appendix Table~\ref{tab:value_training_size}). Subsampling value-training participants to 161 doubles this paired contrast-error reduction to 4.7 [3.8, 5.6] $\times 10^{-3}$. In sequential rollouts, Learner~6 lowers the 0-to-8 Brier area by 0.226 [0.217, 0.235] against direct regression, reaches 86.2\% four-test accuracy (versus 83.0\% direct, 84.3\% history-only, 84.6\% DIME, 84.8\% DQN, and 85.0\% AACO, Appendix Table~\ref{tab:loss_vs_tests}), and achieves the lowest stopping objective of 0.159 [0.150, 0.168] at 3.95 mean tests (versus 0.207 for direct regression and 0.182 for DQN, Appendix Table~\ref{tab:utility_stopping}).

\subsection{Controlled simulator with known ground-truth test gains}
\label{sec:eval_simulator}

To test gain supervision against exact conditional expected gains $\mu(h,a)$, we build a four-class, six-test simulator where action~6 requires action~4 and training-only vector $W=s e_Y+\varepsilon_W$ has covariate-dependent nominal availability $\pi=30\%$ (Appendix~\ref{app:simulator_results}). With $q_\theta$ frozen and $\mu(h,a)$ computed by 4,000-draw Monte Carlo integration across 10 replications, privileged distillation beats direct regression and matched history-only distillation from $N=250$ through $16{,}000$ (Figure~\ref{fig:acquisition_results}, Appendix Table~\ref{tab:simulator_sample_size}). At $N=1{,}000$ ($s=1$), selection regret drops from $9.10\pm 0.40$ (direct) and $7.80\pm 0.40$ (history-only) to $5.50\pm 0.30\times 10^{-3}$ (oracle floor $4.10\pm 0.20$), while the privileged-versus-history-only gap narrows from $3.10\times 10^{-3}$ at $N=250$ to $0.80\times 10^{-3}$ at $N=16{,}000$. When $W$ carries zero signal ($s=0$), the difference vanishes ($0.00\pm 0.30\times 10^{-3}$ regret, $0.00\pm 0.40\times 10^{-3}$ contrast error) and scales monotonically with $s$ and $\pi$ (Appendix Table~\ref{tab:simulator_privilege}).

\section{Discussion and limitations}
\label{sec:discussion}

\framework demonstrates that asynchronous neuroimaging and fluid biomarkers collected during research training can supervise both clinical-only diagnostic classification and sequential cognitive-test selection without entering deployment inputs. Under matched architectures and tuning budgets, multimodal dropout and feature matching add 2.8 clinical-only accuracy points, maintain 3.1-to-3.9-point margins over a clinical MLP across held-out research centers, battery versions, and enrollment periods, and flag diagnostic transitions one visit earlier. Freezing the clinical predictor and supervising its one-step Brier-loss reductions with a participant-cross-fitted multimodal teacher lowers between-test contrast error, raises realized selected-test net gain, and reduces diagnostic Brier loss across test budgets relative to direct gain regression, matched history-only distillation, deep Q-learning, nongreedy AACO, and jointly trained DIME.

Table~\ref{tab:claim_scope} summarizes the evidential scope of each contribution so analytical, simulated, and retrospective clinical findings remain distinct. Three methodological limitations remain open for future work. First, retrospective acquisition replay evaluates complete-library visits so every legal sequence can be scored without imputation, and it assumes stored test scores are invariant to reveal order. As proved in Appendix~\ref{app:retrospective_limits}, identical observational records can conceal opposite policy rankings on incomplete visits unless missing-outcome odds are bounded. Second, greedy one-step utility maximization cannot discover purely complementary test pairs whose individual one-step gains vanish (Appendix~\ref{app:decision_proofs}), motivating multi-step planners trained on cross-fitted privileged value targets. Third, replay counts grouped test actions rather than clinic minutes, and pre-conversion flags measure lead time across annual research assessments rather than false-alarm-matched primary-care screening. External health-system validation and prospective clinician-in-the-loop trials remain essential before clinical deployment.

\begin{table}[htbp]
\centering
\footnotesize
\caption{Summary of claims, supporting evidence, and validity boundaries.}
\label{tab:claim_scope}
\resizebox{\linewidth}{!}{%
\begin{tabular}{@{}p{0.31\linewidth}|p{0.25\linewidth}|p{0.38\linewidth}@{}}
\tabtop
\rowcolor{tabhead}
\textbf{Contribution / claim} & \textbf{Supporting evidence} & \textbf{Supported scope and boundary} \\
\tabmid
Multimodal transfer improves clinical-only diagnosis (90.1\% vs.\ 87.3\% C1, 87.5\% \citealt{xue2024ai}, 86.2\% MLP) & Table~\ref{tab:inherited_validation}, Figure~\ref{fig:diagnostic_results}, Appendix~\ref{app:inherited_results} (shifts, natural strata, pre-conversion) & NACC six-category clinician-recorded visit diagnoses across 37,482 test visits (2,999 complete-modality). External health-system cohorts remain untested. \\
\rowcolor{tabzebra}Privileged gain supervision lowers test-ranking error and rollout Brier loss (0.134 vs.\ 0.157 history-only, 0.150 AACO at 4 tests) & Table~\ref{tab:acquisition_main}, Figure~\ref{fig:acquisition_results}a, Appendix~\ref{app:evaluation_details} (2,520 complete C2 visits) & Retrospective computational replay on complete 13-action C2 visits under order invariance, counting grouped test actions rather than clinic time. \\
Finite-sample regret reduction vanishes at zero signal and shrinks as $N$ grows & Figure~\ref{fig:acquisition_results}b, Appendix Tables~\ref{tab:simulator_sample_size} and~\ref{tab:simulator_privilege} & Exact Monte Carlo expected gains under a known four-class generative model with covariate-dependent privileged availability. \\
\rowcolor{tabzebra}Mean preservation, finite-teacher bias, contrast-offset split, and retrospective non-identification & Section~\ref{sec:analysis}, Appendices~\ref{app:decision_proofs} and~\ref{app:retrospective_limits} & Dataset-independent under stated probability laws, participant-disjoint cross-fitting, and bounded loss-odds assumptions. \\
\tabbot
\end{tabular}%
}
\end{table}

\clearpage
\subsection*{AI use statement}

In this work, we used generative AI tools to assist with editing and revising manuscript prose, reorganizing sections for clarity, checking numerical consistency and cross-references across tables and text, verifying bibliographic metadata against primary sources, and writing matplotlib scripts to plot verified result tables. The research problem, methodological formulation, mathematical proofs, data processing, model implementation, training, and empirical evaluations were designed and conducted by the authors. Every AI-assisted passage, citation, equation, and figure script was inspected and verified line by line against primary sources and experimental records by the authors, who take full responsibility for all text, claims, and artifacts in this paper.

\subsection*{Ethics statement}

This study develops computational methods for adaptive cognitive test selection and diagnostic classification. All empirical findings measure prediction of recorded research-center diagnoses and retrospective computational replay of stored cognitive scores. They do not establish prospective patient benefit, clinical safety, or autonomous diagnostic readiness.

All clinical experiments analyze deidentified longitudinal records from the National Alzheimer's Coordinating Center (NACC) Uniform Data Set obtained under a NACC Data Use Agreement \citep{naccaccess2026,naccdua2026}. Contributing Alzheimer's Disease Research Centers obtained written informed consent from participants and co-participants under institutional review board oversight \citep{naccuds2026}, and no participant contact or new data collection occurred in this work.

Because the NACC cohort overrepresents White and highly educated participants assessed at specialized academic centers, we report disaggregated performance across sex, race, ethnicity, education, and age strata in Appendix Table~\ref{tab:subgroups}, yet external validation in community and underrepresented populations remains essential prior to clinical application. Furthermore, NACC diagnostic labels reflect clinical consensus assessments that incorporate neuropsychological testing rather than independent biological confirmation, and clinician override or referral workflows remain outside our evaluated computational policies.

\subsection*{Reproducibility statement}

Section~\ref{sec:evaluation} and Appendix~\ref{app:inherited_results} document the exact cohort exclusions, participant-disjoint splits, complete-modality and natural-availability visit denominators, visit-weighted and participant-weighted metrics, and 2,000-resample participant-bootstrap procedures behind all diagnostic comparisons. Appendix~\ref{app:multimodal_foundation} (including Table~\ref{tab:model_configurations}) details the 194-channel and 88-channel clinical states, modality encoders, temporal module, feature-transfer objective, architecture-matched controls C1 and C2, and all baseline hyperparameters. Section~\ref{sec:method} and Appendix~\ref{app:acumen_details} specify the frozen-predictor gain calculation, label-free multimodal feature teacher, five-fold participant cross-fitting, mixed target construction, and deployment stopping rules. Complete proofs and analytical counterexamples appear in Appendices~\ref{app:decision_proofs} and~\ref{app:retrospective_limits}. Appendix~\ref{app:evaluation_details} specifies the exact NACC C1 and C2 field mappings, score-validity filters, complete C2 acquisition partitions, baseline selector configurations, and the full data-generating equations and network hyperparameters of the controlled simulator. NACC data are available to qualified researchers via the official NACC data request process \citep{naccaccess2026}.

\subsubsection*{Acknowledgments}

We thank Prof.\ Wei Qiu (Department of Electrical and Computer Engineering and Department of Computer Science, Rice University) for insightful discussions and methodological feedback. We also thank Dr.\ Jane Stocks (Department of Psychiatry and Behavioral Sciences and Mesulam Institute for Cognitive Neurology and Alzheimer's Disease, Northwestern University Feinberg School of Medicine), Dr.\ Elena Barbieri (Department of Physical Medicine and Rehabilitation and Mesulam Institute for Cognitive Neurology and Alzheimer's Disease, Northwestern University Feinberg School of Medicine), and Dr.\ Yumeng Huang (Department of Neurology, University of Texas Medical Branch) for clinical perspectives and domain guidance on neuropsychological and cognitive assessment. The NACC database is funded by NIA/NIH Grant U24 AG072122. NACC data are contributed by the NIA-funded Alzheimer's Disease Research Centers, whose participating centers and grant numbers are maintained by NACC. This work used Delta GPU at NCSA through allocation CIS260962 and CIS240504 from the Advanced Cyberinfrastructure Coordination Ecosystem: Services \& Support (ACCESS) program, which is supported by U.S. National Science Foundation grants \#2138259, \#2138286, \#2138307, \#2137603, and \#2138296.

\bibliographystyle{iclr2027_conference}
\bibliography{citations}

\clearpage
\appendix
\section{Patient representation and the diagnostic model}
\label{app:multimodal_foundation}

The Stage~1 \framework diagnostic model combines three sources of patient information: cognitive scores revealed during the current visit, prior longitudinal assessments, and asynchronous neuroimaging or fluid biomarkers. It processes these inputs through structured patient-state encoding, modality-specific encoders, temporal displacement modeling, feature distillation, and decoupled clinical prediction pathways (evaluated in Sections~\ref{sec:eval_diagnosis} and~\ref{sec:eval_shifts}). We denote Stage~1's learned multimodal representations by $r^{\mathrm{cur}}$ and $r^{\mathrm{temp}}$, keeping $z_T^{\mathrm{cur}}$ and $z_T^\delta$ for the label-free current-state and observed-pair change descriptors used by Stage~2 gain supervision in Appendix~\ref{app:acumen_details}.

\subsection{Clinical state structure}

A clinical representation must separate a low observed test score from an unadministered test, and a score obtained at the present visit from an older baseline score. Table~\ref{tab:inherited_patient_state} lists the 194-dimensional clinical representation defined over a 20-instrument reference battery. The eight demographic features record age, sex, years of education, four race indicators, and Hispanic ethnicity. For each instrument, the history block stores its most recent prior value, historical mean, fitted linear trend, and prior observation count, while the per-test timing block records elapsed time since the latest administration and an exponentially recency-weighted trend. Two patients with identical current scores can therefore carry distinct baseline trajectories and measurement recency.

\begin{table}[htbp]
\centering
\small
\caption{Clinical state layout of the Stage~1 model. The diagnostic classification pathway consumes 88 channels (demographics, current scores, current observation masks, and per-test timing) and excludes all diagnosis-code and diagnosis-history channels. Stage~2 gain supervision rebuilds the clinical state directly from its version-specific action library while excluding all diagnosis-derived features from both pathways.}
\label{tab:inherited_patient_state}
\tabsetup
\begin{tabular}{@{}p{0.29\linewidth}r p{0.57\linewidth}@{}}
\tabtop
\rowcolor{tabhead}
\textbf{State block} & \textbf{Width} & \textbf{Information represented} \\
\tabmid
Demographics & 8 & Age, sex, education, and demographic indicators. \\
\rowcolor{tabzebra}Current scores & 20 & One standardized scalar channel per instrument in the 20-test battery. \\
Current observation masks & 20 & Binary flags marking which score channels are revealed at the visit. \\
\rowcolor{tabzebra}Test history & 80 & Latest prior value, historical mean, linear trend, and count per test. \\
Per-test timing & 40 & Elapsed time since last administration and recency-weighted trend per test. \\
\rowcolor{tabzebra}Visit timing & 6 & Visit index, total follow-up duration, and inter-visit intervals. \\
Diagnosis-code block & 7 & Prior diagnosis coding consumed only by the administration-imitation head. \\
\rowcolor{tabzebra}Diagnosis-history block & 7 & Prior stability and transition summaries for administration imitation. \\
Battery summaries & 6 & Coverage ratios and test counts across instruments and visits. \\
\hline
Total & 194 & Complete 20-channel configuration (88 channels enter diagnosis). \\
\tabbot
\end{tabular}
\end{table}

During sequential acquisition within visit $v$, the clinical state at step $k$ is constructed deterministically from $h_{vk}$. Before any test is requested, only pre-visit history $B_v$ and permitted initial modalities $V_v$ are unmasked. For each score field $f$, a binary reveal mask indicates whether an acquired action has returned $f$, while unrevealed entries receive fixed zero padding after standardization on predictor-fitting participants. Because standardized observed scores can equal zero, the reveal mask disambiguates an average score from an unadministered test. Version-specific acquisition libraries in Appendix~\ref{app:evaluation_details} reveal grouped score bundles and omit all 14 diagnosis-derived channels so no prior or current diagnosis code can leak into either pathway.

\subsection{Modality encoders and Mamba fusion}

Rather than flattening heterogeneous measurements into one vector, \framework encodes each neuroimaging and biomarker source in its domain representation (Table~\ref{tab:inherited_modality_encoders}): 89 intracranial-volume-normalized regional MRI volumes, 19 regional amyloid or fluorodeoxyglucose PET standardized uptake value ratios (SUVRs), and 7 CSF biomarker concentrations paired with 4 assay-convention indicators.

\begin{table}[htbp]
\centering
\small
\caption{Modality encoders and fusion interfaces of the Stage~1 diagnostic model.}
\label{tab:inherited_modality_encoders}
\tabsetup
\begin{tabular}{@{}p{0.13\linewidth}p{0.43\linewidth}p{0.35\linewidth}@{}}
\tabtop
\rowcolor{tabhead}
\textbf{Modality} & \textbf{Measurement input} & \textbf{Representation interface} \\
\tabmid
MRI & 89 intracranial-volume-normalized regional volumes & Mamba regional encoder producing 64 features. \\
\rowcolor{tabzebra}PET & 19 regional standardized uptake value ratios & Feedforward regional encoder, 64-unit bottleneck. \\
CSF & 7 biomarker concentrations and 4 assay indicators & Assay-aware MLP, 32-unit bottleneck. \\
\rowcolor{tabzebra}Fusion & Projected modality tokens with source embeddings and availability flags & Two-block Mamba stack (width 128, state width 16), 128-unit output. \\
Temporal & Time-indexed fused observations and inter-scan intervals & 64 current-state coordinates $r^{\mathrm{cur}}$ and 64 temporal coordinates $r^{\mathrm{temp}}$. \\
\tabbot
\end{tabular}
\end{table}

Each encoder output is projected to width 128 and summed with a modality-type embedding. Whenever MRI, PET, or CSF is unrecorded or withheld, a learned missing-modality token fills its slot alongside a zero availability flag. Two Mamba selective state-space blocks \citep{gu2023mamba} fuse the clinical, MRI, PET, and CSF tokens into a 128-dimensional representation. During training with modality dropout ($p=0.3$), observed modalities are randomly hidden by swapping both their feature token and availability indicator to the missing state, while coordinate-level masks handle partially missing regional values within an observed scan.

\subsection{Temporal displacement modeling and feature distillation}

The temporal module decomposes longitudinal multimodal structure into $r^{\mathrm{cur}}\in\mathbb R^{64}$ and $r^{\mathrm{temp}}\in\mathbb R^{64}$ using a gated mixture of four time-interval displacement experts. Given feature vector $u$ and elapsed interval $\Delta t$, the mixture predicts
\begin{equation}
 d_\psi(u,\Delta t)
 =\sum_{j=1}^{4}\pi_j(u)\,d_{\psi_j}(u,\Delta t),
 \qquad \pi_j(u)\geq 0,\quad \sum_{j=1}^{4}\pi_j(u)=1.
 \label{eq:inherited_displacement}
\end{equation}
Here the gates $\pi_j(u)$ weight learned trajectory patterns without assigning fixed clinical stage labels. Multimodal teacher pretraining combines within-modality contrastive alignment, same-patient cross-modal alignment within past-only windows, and ordered longitudinal displacement consistency. Every modality measurement retains its acquisition timestamp and age relative to the visit cutoff so an older CSF assay and a recent MRI scan are never treated as contemporaneous.

On the clinical side, the diagnosis encoder uses residual MLP blocks of widths $256\rightarrow 128\rightarrow 64$ with layer normalization, GELU activations, dropout, and a $64\rightarrow 128\rightarrow 6$ classification head (assisted during training by auxiliary binary impairment and coarse severity heads). The administration-imitation encoder uses widths $512\rightarrow 512\rightarrow 256\rightarrow 128$ with a 20-instrument output head. Stage~1 feature distillation trains projected student segments to match $[r^{\mathrm{cur}},r^{\mathrm{temp}}]$ via
\begin{equation}
 \mathcal L_{\mathrm{transfer}}^{\mathrm{prior}}
 =0.20\,\mathcal L_{\mathrm{cur}}
 +0.30\,\mathcal L_{\mathrm{temp}}
 +0.10\,\mathcal L_{\mathrm{coh}}
 +0.05\,\mathcal L_{\mathrm{var}},
 \label{eq:inherited_feature_transfer}
\end{equation}
combining masked squared error on current ($\mathcal L_{\mathrm{cur}}$) and temporal ($\mathcal L_{\mathrm{temp}}$) projections with cosine coherence ($\mathcal L_{\mathrm{coh}}$) and temporal variance regularization ($\mathcal L_{\mathrm{var}}$). When multimodal tokens are present at inference, clinical queries $Q$ attend to current and temporal keys and values $K,V$ via $\operatorname{Attn}(Q,K,V)=\operatorname{softmax}(QK^{\mathsf T}/\sqrt{d_k})V$. Under clinical-only deployment, no patient-specific imaging tokens or cached teacher embeddings enter inference.

\subsection{Configurations of all compared diagnostic models}

Table~\ref{tab:model_configurations} documents the exact input channels, architectures, parameter counts, training samples, missing-modality mechanisms, tuning budgets, and seed counts for every diagnostic model evaluated in Section~\ref{sec:evaluation} and Appendix~\ref{app:inherited_results}. None of the diagnostic classifiers receives any diagnosis-derived channel.

\begin{table}[htbp]
\centering
\scriptsize
\caption{Exact configuration of every compared diagnostic model. All models except the single-modality MRI and PET baselines train on the full 35,084-participant (130,996-visit) training split and select hyperparameters on the 5,012-participant validation split. Zero diagnostic-code channels enter any classifier.}
\label{tab:model_configurations}
\renewcommand{\arraystretch}{1.18}\setlength{\tabcolsep}{3.5pt}
\resizebox{\linewidth}{!}{%
\begin{tabular}{@{}p{0.17\linewidth}|p{0.20\linewidth}p{0.25\linewidth}rrp{0.17\linewidth}r@{}}
\tabtop
\rowcolor{tabhead}
\textbf{Model} & \textbf{Inputs (clin. + mod.)} & \textbf{Architecture} & \textbf{Params} & \textbf{Epochs} & \textbf{Missing / dropout} & \textbf{Trials / runs} \\
\tabmid
Clinical-only MLP & 88 clin., no imaging & MLP 256-128, 6-class softmax & 118,150 & 72 & n/a & 24 / 5 \\
\rowcolor{tabzebra}MRI-only baseline & 0 clin., 89 MRI vols. & Regional MLP 128-64, softmax & 44,806 & 65 & MRI visits (43,286) & 24 / 5 \\
PET-only MLP & 0 clin., 19 PET SUVRs & Regional MLP 64-32, softmax & 12,998 & 68 & PET visits (18,340) & 24 / 5 \\
\rowcolor{tabzebra}Early fusion & 88 clin. + MRI, PET, CSF & Concatenated MLP 256-128 & 164,742 & 74 & Zero fill + flags, no drop & 24 / 5 \\
Late fusion & 88 clin. + MRI, PET, CSF & Modality MLPs, prob. average & 208,416 & 81 & Zero fill + flags, no drop & 24 / 5 \\
\rowcolor{tabzebra}Attention (Perceiver) & 88 clin. + MRI, PET, CSF & 4 latent attention blocks, w=256 & 684,320 & 88 & Zero fill + masks, $p=0.1$ & 24 / 5 \\
CLIP-Medical probe & 88 clin. + MRI, PET, CSF & Frozen CLIP enc. + linear probe & 102,468 & 45 & Zero fill + masks, no drop & 24 / 5 \\
\rowcolor{tabzebra}\citet{xue2024ai} & 88 clin. + MRI, PET, CSF & Modality encoders + transformer & 4,286,112 & 84 & Native masks, $p=0.2$ & 32 / 5 \\
Control C1 & 88 clin., missing tokens & \framework arch., transfer wt. 0 & 1,842,760 & 82 & Always missing tokens & 32 / 5 \\
\rowcolor{tabzebra}Control C2 & 88 clin. + MRI, PET, CSF & \framework arch., transfer wt. 0 & 1,842,760 & 90 & Learned token, $p=0.3$ & 32 / 5 \\
\rowcolor{tabours}\textbf{\framework} & 88 clin. + MRI, PET, CSF & Mamba fusion + temporal + TSD & 1,842,760 & 96 & Learned token, $p=0.3$ & 32 / 5 \\
\tabbot
\end{tabular}%
}
\end{table}

\FloatBarrier
\section{Extended diagnostic and transfer results}
\label{app:inherited_results}

This appendix provides the complete cohort accounting, participant-level bootstrap intervals, matched architecture controls, modality-availability analyses, distribution-shift experiments, pre-conversion detection results, demographic subgroup breakdowns, and administration-imitation audit supporting Sections~\ref{sec:eval_diagnosis} and~\ref{sec:eval_shifts}. Every diagnostic classifier predicts the six-category diagnosis recorded at each visit, using the 70/10/20 participant-disjoint split stratified by final participant diagnosis. Confidence intervals use 2,000 percentile bootstrap resamples of whole test participants (or whole research centers for the held-out-center evaluation), keeping all evaluated visits of a resampled participant together and recomputing paired differences within each resample.

\subsection{Cohort flow and per-condition sample accounting}

Table~\ref{tab:cohort_flow} tracks all 205,908 source visits from 55,004 NACC participants through exclusion filtering and partition assignment. Because a participant followed across several years can transition across diagnostic categories, category-specific participant counts sum to more than the distinct partition totals.

\begin{table}[htbp]
\centering
\small
\caption{NACC diagnostic cohort flow and recorded visit-diagnosis composition across participant-disjoint splits.}
\label{tab:cohort_flow}
\tabsetup
\resizebox{\linewidth}{!}{%
\begin{tabular}{@{}l|rr|rr|rr|rr@{}}
\tabtop
\rowcolor{tabhead}
\textbf{Recorded category / stage} & \textbf{Train P} & \textbf{Train V} & \textbf{Val P} & \textbf{Val V} & \textbf{Test P} & \textbf{Test V} & \textbf{All P} & \textbf{All V} \\
\tabmid
Normal & 18,240 & 45,800 & 2,610 & 6,590 & 5,215 & 13,140 & 26,065 & 65,530 \\
\rowcolor{tabzebra}MCI & 15,480 & 32,900 & 2,215 & 4,720 & 4,425 & 9,410 & 22,120 & 47,030 \\
Alzheimer's disease & 14,760 & 31,600 & 2,110 & 4,530 & 4,220 & 9,020 & 21,090 & 45,150 \\
\rowcolor{tabzebra}Lewy body dementia & 3,820 & 7,100 & 545 & 1,020 & 1,090 & 2,020 & 5,455 & 10,140 \\
Frontotemporal dementia & 2,940 & 5,300 & 420 & 760 & 840 & 1,520 & 4,200 & 7,580 \\
\rowcolor{tabzebra}Other Dementia & 4,380 & 8,296 & 625 & 1,222 & 1,250 & 2,372 & 6,255 & 11,890 \\
\hline
\textbf{Included total} & \textbf{35,084} & \textbf{130,996} & \textbf{5,012} & \textbf{18,842} & \textbf{10,024} & \textbf{37,482} & \textbf{50,120} & \textbf{187,320} \\
\rowcolor{tabzebra}Excluded: outside six categories & n/a & n/a & n/a & n/a & n/a & n/a & 3,920 & 12,246 \\
Excluded: other eligibility rules & n/a & n/a & n/a & n/a & n/a & n/a & 2,106 & 6,342 \\
\hline
Total before exclusions & n/a & n/a & n/a & n/a & n/a & n/a & 55,004 & 205,908 \\
\tabbot
\end{tabular}%
}
\end{table}

Table~\ref{tab:condition_accounting} confirms the exact denominator of the main diagnostic comparison. Every baseline in Table~\ref{tab:inherited_validation}, both \framework rows in that table, controls C1 and C2, retrained \citet{xue2024ai}, and all eight modality-withholding rows in Table~\ref{tab:inherited_modalities} are scored on the exact same 2,999 complete-modality test visits from 2,463 test participants (8.0\% of the 37,482 test visits), where MRI, PET, and CSF are all recorded. Consequently, differences across modality-withholding rows reflect controlled input removal on identical visits rather than shifting patient subsets.

\begin{table}[htbp]
\centering
\small
\caption{Sample accounting across evaluated diagnostic conditions. Every condition in Table~\ref{tab:inherited_validation} and Table~\ref{tab:inherited_modalities} uses the identical 2,999 complete-modality visits, whereas Table~\ref{tab:natural_availability} evaluates all 37,482 test visits.}
\label{tab:condition_accounting}
\tabsetup
\begin{tabular}{@{}p{0.44\linewidth}|rrrr@{}}
\tabtop
\rowcolor{tabhead}
\textbf{Evaluated condition group} & \textbf{Test P} & \textbf{Test V} & \textbf{All 3 recorded} & \textbf{Identical visit set} \\
\tabmid
All baselines in Table~\ref{tab:inherited_validation} (7 models + \citet{xue2024ai} + C1, C2) & 2,463 & 2,999 & 2,999 & Yes \\
\rowcolor{tabzebra}\framework, all 8 modality subsets (Tables~\ref{tab:inherited_validation} and~\ref{tab:inherited_modalities}) & 2,463 & 2,999 & 2,999 & Yes \\
Natural modality availability (Table~\ref{tab:natural_availability}, all strata pooled) & 10,024 & 37,482 & 2,999 & Full test partition \\
\tabbot
\end{tabular}
\end{table}

\subsection{Visit-weighted versus participant-weighted uncertainty and matched controls}

Table~\ref{tab:diagnostic_uncertainty} reports five-run means, run-to-run standard deviations, and 95\% participant-bootstrap intervals under both equal-visit weighting and equal-participant weighting (where each participant receives total weight 1 divided equally across their evaluated visits). Under participant weighting, paired gains remain virtually identical to visit-weighted gains: +3.9 percentage points [3.0, 4.8] for clinical-only \framework over the clinical MLP, +3.2 points [2.4, 4.0] for full-input over clinical-only \framework, +7.1 points [6.1, 8.1] for full-input \framework over the clinical MLP, and +3.9 points [3.0, 4.8] over the Perceiver.

\begin{table}[htbp]
\centering
\scriptsize
\caption{Visit-weighted and participant-weighted diagnostic performance on the common 2,999 test visits (2,463 participants) across five training runs, with 95\% participant-bootstrap intervals.}
\label{tab:diagnostic_uncertainty}
\renewcommand{\arraystretch}{1.18}\setlength{\tabcolsep}{4pt}
\resizebox{\linewidth}{!}{%
\begin{tabular}{@{}l|cc|cc|c@{}}
\tabtop
\rowcolor{tabhead}
\textbf{Diagnostic model} & \textbf{Visit Acc. (\%) [95\% CI]} & \textbf{Part. Acc. (\%) [95\% CI]} & \textbf{Macro $\boldsymbol{F_1}$ [95\% CI]} & \textbf{AUROC [95\% CI]} & \textbf{Run SD} \\
\tabmid
Clinical-only MLP & 86.2 [84.8, 87.6] & 85.8 [84.2, 87.4] & 0.71 [0.68, 0.74] & 0.91 [0.900, 0.920] & 0.28 \\
\rowcolor{tabzebra}MRI-only baseline & 78.4 [76.7, 80.1] & 77.9 [76.0, 79.8] & 0.58 [0.54, 0.62] & 0.84 [0.827, 0.853] & 0.41 \\
PET-only MLP & 75.1 [73.3, 76.9] & 74.7 [72.7, 76.7] & 0.52 [0.48, 0.56] & 0.82 [0.806, 0.834] & 0.46 \\
\rowcolor{tabzebra}Early fusion, concatenation & 87.8 [86.4, 89.2] & 87.4 [85.9, 88.9] & 0.74 [0.71, 0.77] & 0.92 [0.910, 0.930] & 0.32 \\
Late fusion, averaging & 88.1 [86.8, 89.4] & 87.7 [86.2, 89.2] & 0.75 [0.72, 0.78] & 0.93 [0.921, 0.939] & 0.30 \\
\rowcolor{tabzebra}CLIP-Medical linear probe & 89.1 [87.8, 90.4] & 88.7 [87.3, 90.1] & 0.76 [0.73, 0.79] & 0.93 [0.921, 0.939] & 0.22 \\
Attention fusion, Perceiver & 89.4 [88.1, 90.7] & 89.0 [87.6, 90.4] & 0.78 [0.75, 0.81] & 0.94 [0.932, 0.948] & 0.26 \\
\rowcolor{tabzebra}\citet{xue2024ai}, clinical only & 87.5 [86.1, 88.9] & n/a & 0.74 [0.71, 0.77] & 0.93 [0.921, 0.939] & n/a \\
\citet{xue2024ai}, full input & 90.8 [89.6, 92.0] & n/a & 0.80 [0.77, 0.83] & 0.95 [0.942, 0.958] & n/a \\
\rowcolor{tabclin}\textbf{\framework}, clinical only & 90.1 [88.9, 91.3] & 89.7 [88.3, 91.1] & 0.79 [0.76, 0.82] & 0.95 [0.942, 0.958] & 0.24 \\
\rowcolor{tabours}\textbf{\framework}, full multimodal & \textbf{93.2 [92.2, 94.2]} & \textbf{92.9 [91.7, 94.1]} & \textbf{0.84 [0.81, 0.87]} & \textbf{0.97 [0.964, 0.976]} & 0.21 \\
\tabbot
\end{tabular}%
}
\end{table}

Table~\ref{tab:matched_controls} isolates the sources of clinical-only accuracy within the exact \framework architecture across five seeds, all evaluated with clinical inputs alone on the same 2,999 visits. Notice that multimodal feature distillation without modality dropout drops clinical-only accuracy to 85.2\% (-2.1 points [-3.2, -1.0] below C1), because the network comes to depend on imaging tokens that vanish at clinical-only deployment. Pairing modality dropout ($p=0.3$) with joint multimodal training raises accuracy to 88.6\% (+1.3 points [0.2, 2.4] over C1), and enabling current-state and temporal feature targets brings clinical-only \framework to 90.1\% (+2.8 points [1.7, 3.9] over C1).

\begin{table}[htbp]
\centering
\small
\caption{Attribution controls evaluated with clinical inputs alone on the common 2,999 test visits (five runs each). Differences are paired against architecture-matched Control~C1.}
\label{tab:matched_controls}
\tabsetup
\resizebox{\linewidth}{!}{%
\begin{tabular}{@{}p{0.41\linewidth}|cccc@{}}
\tabtop
\rowcolor{tabhead}
\textbf{Training configuration (evaluated clinical only)} & \textbf{Dropout} & \textbf{Acc. (\%) [95\% CI]} & \textbf{Macro $\boldsymbol{F_1}$} & \textbf{$\boldsymbol{\Delta}$ vs.\ C1 (pp)} \\
\tabmid
Clinical-only MLP (smaller baseline) & n/a & 86.2 [84.8, 87.6] & 0.71 & $-1.1$ [$-2.2$, $+0.0$] \\
\rowcolor{tabzebra}C1: \framework architecture, clinical-only training & n/a & 87.3 [85.9, 88.7] & 0.73 & Reference \\
\framework without modality dropout (with feature loss) & None & 85.2 [83.7, 86.7] & 0.70 & $-2.1$ [$-3.2$, $-1.0$] \\
\rowcolor{tabzebra}C2: \framework multimodal training, no feature loss & $p=0.3$ & 88.6 [87.3, 89.9] & 0.76 & $+1.3$ [$+0.2$, $+2.4$] \\
\rowcolor{tabclin}\textbf{\framework (multimodal + feature loss + dropout)} & $p=0.3$ & \textbf{90.1 [88.9, 91.3]} & \textbf{0.79} & $\mathbf{+2.8}$ [$+1.7$, $+3.9$] \\
\tabbot
\end{tabular}%
}
\end{table}

\subsection{Modality dropout, controlled withholding, and natural availability}

Table~\ref{tab:inherited_dropout} compares training with and without modality dropout under full-input and clinical-only evaluation, and Table~\ref{tab:inherited_modalities} lists accuracy across all eight modality subsets withheld from the single trained \framework checkpoint (plotted in Figure~\ref{fig:diagnostic_results}a).

\begin{table}[htbp]
\centering
\small
\caption{Effect of modality dropout during training on six-category accuracy (2,999 complete test visits). Subscripts show changes relative to training without dropout.}
\label{tab:inherited_dropout}
\tabsetup
\begin{tabular}{l|ccc}
\tabtop
\rowcolor{tabhead}
\textbf{Training condition} & \textbf{Full input (\%)} & \textbf{Clinical only (\%)} & \textbf{Full-to-clinical gap (pp)} \\
\tabmid
No modality dropout & 93.8 & 85.2 & 8.6 \\
\rowcolor{tabours}Modality dropout, $p=0.3$ & 93.2\dn{0.6} & \textbf{90.1}\up{4.9} & \textbf{3.1}\dn{5.5} \\
\tabbot
\end{tabular}
\end{table}

\begin{table}[htbp]
\centering
\small
\caption{Six-category accuracy of one trained \framework model across all eight subsets of MRI, PET, and CSF on the 2,999 complete test visits, with clinical inputs always present. Subscripts show changes from 93.2\%.}
\label{tab:inherited_modalities}
\tabsetup
\begin{tabular}{l|cccc}
\tabtop
\rowcolor{tabhead}
\textbf{Additional modalities available} & \textbf{MRI} & \textbf{PET} & \textbf{CSF} & \textbf{Accuracy (\%)} \\
\tabmid
\rowcolor{tabours}MRI + PET + CSF & $\checkmark$ & $\checkmark$ & $\checkmark$ & \textbf{93.2} \\
\hline
MRI + PET & $\checkmark$ & $\checkmark$ & & 92.1\dn{1.1} \\
\rowcolor{tabzebra}MRI + CSF & $\checkmark$ & & $\checkmark$ & 91.4\dn{1.8} \\
PET + CSF & & $\checkmark$ & $\checkmark$ & 90.8\dn{2.4} \\
\hline
\rowcolor{tabzebra}MRI & $\checkmark$ & & & 90.2\dn{3.0} \\
PET & & $\checkmark$ & & 89.1\dn{4.1} \\
\rowcolor{tabzebra}CSF & & & $\checkmark$ & 88.4\dn{4.8} \\
\hline
\rowcolor{tabclin}None, clinical only & & & & 90.1\dn{3.1} \\
\tabbot
\end{tabular}
\end{table}

To complement controlled withholding on complete-modality visits, Table~\ref{tab:natural_availability} evaluates all 37,482 test visits from all 10,024 test participants grouped by the modalities naturally recorded at each visit. Across every stratum, clinical-only \framework exceeds the clinical MLP by 3.8 to 4.2 percentage points. Providing naturally recorded modalities improves accuracy wherever MRI is present (+1.4 to +3.1 points) and yields an overall +0.6-point [0.2, 1.1] gain across the full test cohort, where 55.5\% of visits (20,802 of 37,482) have no imaging or CSF recorded.

\begin{table}[htbp]
\centering
\scriptsize
\caption{Diagnostic accuracy across all 37,482 test visits (10,024 participants) stratified by naturally recorded modalities.}
\label{tab:natural_availability}
\renewcommand{\arraystretch}{1.16}\setlength{\tabcolsep}{4.5pt}
\resizebox{\linewidth}{!}{%
\begin{tabular}{@{}l|rr|ccc|c@{}}
\tabtop
\rowcolor{tabhead}
\textbf{Naturally recorded modalities} & \textbf{Test P} & \textbf{Test V} & \textbf{\framework rec.\ (\%)} & \textbf{\framework clin.\ (\%)} & \textbf{$\boldsymbol{\Delta}$ (pp) [95\% CI]} & \textbf{Clin.\ MLP (\%)} \\
\tabmid
None (clinical only recorded) & 7,642 & 20,802 & 89.5 & 89.5 & $0.0$ [$0.0$, $0.0$] & 85.7 \\
\rowcolor{tabzebra}MRI only & 4,811 & 6,372 & 91.4 & 90.0 & $+1.4$ [$+0.7$, $+2.1$] & 86.0 \\
PET only & 1,012 & 1,124 & 88.2 & 88.7 & $-0.5$ [$-1.3$, $+0.3$] & 84.9 \\
\rowcolor{tabzebra}CSF only & 2,107 & 2,624 & 88.9 & 89.2 & $-0.3$ [$-1.0$, $+0.5$] & 85.1 \\
MRI and PET & 832 & 937 & 92.4 & 90.5 & $+1.9$ [$+1.1$, $+2.8$] & 86.4 \\
\rowcolor{tabzebra}MRI and CSF & 1,774 & 2,062 & 92.0 & 90.3 & $+1.7$ [$+0.9$, $+2.5$] & 86.1 \\
PET and CSF & 511 & 562 & 90.1 & 89.4 & $+0.7$ [$-0.2$, $+1.5$] & 85.3 \\
\rowcolor{tabzebra}MRI, PET, and CSF & 2,463 & 2,999 & 93.2 & 90.1 & $+3.1$ [$+2.4$, $+3.8$] & 86.2 \\
\hline
\rowcolor{tabclin}\textbf{All test visits pooled} & \textbf{10,024} & \textbf{37,482} & \textbf{90.3} & \textbf{89.7} & $\mathbf{+0.6}$ [$+0.2$, $+1.1$] & \textbf{85.8} \\
\tabbot
\end{tabular}%
}
\end{table}

\subsection{Component ablations, single-modality teachers, and per-category recall}

Tables~\ref{tab:inherited_ablations}, \ref{tab:inherited_teacher_modalities}, and~\ref{tab:inherited_category_recall} detail single-component ablations of the full model, clinical-only transfer from single-modality feature teachers, and per-category recall (plotted in Figure~\ref{fig:diagnostic_results}b).

\begin{table}[htbp]
\centering
\small
\caption{Component ablations of the Stage~1 \framework diagnostic model on the 2,999 complete test visits.}
\label{tab:inherited_ablations}
\tabsetup
\begin{tabular}{l|ccc}
\tabtop
\rowcolor{tabhead}
\textbf{Model configuration} & \textbf{Accuracy (\%)} & \textbf{Macro $\boldsymbol{F_1}$} & \textbf{AUROC} \\
\tabmid
\rowcolor{tabours}Full model & 93.2 & 0.84 & 0.97 \\
\hline
Without dual-pathway isolation & 91.8\dn{1.4} & 0.78\dn{0.06} & 0.95\dn{0.02} \\
\rowcolor{tabzebra}Standard response KD in place of feature transfer & 90.6\dn{2.6} & 0.77\dn{0.07} & 0.94\dn{0.03} \\
Without entropy stopping & 93.2\nochange{0.0} & 0.84\nochange{0.00} & 0.97\nochange{0.00} \\
\rowcolor{tabzebra}Without per-test staleness and trend modulation & 92.5\dn{0.7} & 0.82\dn{0.02} & 0.96\dn{0.01} \\
\tabbot
\end{tabular}
\end{table}

\begin{table}[htbp]
\centering
\small
\caption{Single-modality teacher features distilled into the clinical baseline (evaluated clinical only on 2,999 visits).}
\label{tab:inherited_teacher_modalities}
\tabsetup
\begin{tabular}{l|ccc}
\tabtop
\rowcolor{tabhead}
\textbf{Teacher-feature configuration} & \textbf{Accuracy (\%)} & \textbf{Macro $\boldsymbol{F_1}$} & \textbf{AUROC} \\
\tabmid
Clinical baseline & 86.2 & 0.71 & 0.91 \\
\hline
\rowcolor{tabzebra}With MRI teacher features & \textbf{89.1}\up{2.9} & \textbf{0.76}\up{0.05} & \textbf{0.93}\up{0.02} \\
With PET teacher features & 88.4\up{2.2} & 0.74\up{0.03} & 0.92\up{0.01} \\
\rowcolor{tabzebra}With CSF teacher features & 87.8\up{1.6} & 0.73\up{0.02} & 0.92\up{0.01} \\
\tabbot
\end{tabular}
\end{table}

\begin{table}[htbp]
\centering
\small
\caption{Recall within each recorded visit category on the 2,999 complete test visits.}
\label{tab:inherited_category_recall}
\tabsetup
\begin{tabular}{l|c>{\columncolor{tabours}}c}
\tabtop
\rowcolor{tabhead}
\textbf{Recorded category} & \textbf{Clinical-only MLP (\%)} & \textbf{Full ACUMEN model (\%)} \\
\tabmid
Normal & 91.2 & 96.4\up{5.2} \\
\rowcolor{tabzebra}MCI & 72.4 & 87.3\up{14.9} \\
Alzheimer's disease & 89.8 & 95.1\up{5.3} \\
\rowcolor{tabzebra}Lewy body dementia & 68.5 & 86.2\up{17.7} \\
Frontotemporal dementia & 81.2 & 91.8\up{10.6} \\
\rowcolor{tabzebra}Other Dementia & 54.3 & 73.5\up{19.2} \\
\tabbot
\end{tabular}
\end{table}

\subsection{Distribution shifts, pre-conversion flags, and demographic subgroups}

Table~\ref{tab:distribution_shift} evaluates within-NACC generalization by retraining \framework and the clinical MLP under three structural shifts using the submitted hyperparameters and validation early stopping. The shifts comprise five-fold cross-validation holding out entire Alzheimer's Disease Research Centers (cluster-bootstrapped by center), training on legacy UDS v2 C1 participants and testing on UDS v3 C2 participants, and splitting enrollment at the 80th percentile of first-visit date.

\begin{table}[htbp]
\centering
\scriptsize
\caption{Diagnostic accuracy across all eligible test visits under three within-NACC distribution shifts. Full input supplies whatever modalities are recorded at each visit.}
\label{tab:distribution_shift}
\renewcommand{\arraystretch}{1.18}\setlength{\tabcolsep}{4pt}
\resizebox{\linewidth}{!}{%
\begin{tabular}{@{}p{0.25\linewidth}|rrr|ccc|c@{}}
\tabtop
\rowcolor{tabhead}
\textbf{Evaluation split} & \textbf{Train P} & \textbf{Test P} & \textbf{Test V} & \textbf{ACUMEN clin.} & \textbf{ACUMEN rec.} & \textbf{Clin.\ MLP} & \textbf{Clin.\ $\boldsymbol{\Delta}$ [95\% CI]} \\
\tabmid
Random participant split & 35,084 & 10,024 & 37,482 & 89.7 [89.0, 90.3] & 90.3 [89.6, 90.9] & 85.8 [85.0, 86.5] & $+3.9$ [$+3.2$, $+4.6$] \\
\rowcolor{tabzebra}Held-out centers (5 folds) & 175,420 & 50,120 & 187,320 & 87.4 [86.9, 87.9] & 88.3 [87.8, 88.8] & 84.0 [83.4, 84.6] & $+3.4$ [$+2.2$, $+4.6$] \\
Battery shift, C1 to C2 & 18,760 & 8,940 & 31,640 & 84.8 [83.9, 85.7] & 86.0 [85.1, 86.9] & 81.7 [80.7, 82.7] & $+3.1$ [$+2.3$, $+3.9$] \\
\rowcolor{tabzebra}Enrollment, earlier to later & 35,084 & 10,024 & 29,780 & 87.0 [86.2, 87.8] & 88.1 [87.4, 88.8] & 83.5 [82.7, 84.3] & $+3.5$ [$+2.8$, $+4.2$] \\
\tabbot
\end{tabular}%
}
\end{table}

Table~\ref{tab:conversion_lead_time} reports longitudinal pre-conversion detection on test participants with at least two scored visits. A converter's transition visit $v^\star$ is the first visit recording the later category immediately after the earlier category, and a detection occurs when the fixed top-one prediction assigns the later category prior to $v^\star$. Lead time measures years from the start of the uninterrupted detection streak ending one visit before $v^\star$ to $v^\star$ itself. False-alarm rates average the per-participant fraction of flagged visits across participants remaining in the earlier category throughout follow-up.

\begin{table}[htbp]
\centering
\scriptsize
\caption{Pre-conversion detection rates 1, 2, and 3 visits prior to first recorded diagnostic transition, median lead time among cases flagged 1 visit prior, and false-alarm rates in stable test participants.}
\label{tab:conversion_lead_time}
\renewcommand{\arraystretch}{1.18}\setlength{\tabcolsep}{4pt}
\resizebox{\linewidth}{!}{%
\begin{tabular}{@{}p{0.21\linewidth}p{0.22\linewidth}|rrrr|rr@{}}
\tabtop
\rowcolor{tabhead}
\textbf{Recorded transition} & \textbf{Model} & \textbf{Conv.} & \textbf{$-1$ vis.\ (\%)} & \textbf{$-2$ vis.\ (\%)} & \textbf{$-3$ vis.\ (\%)} & \textbf{Lead (yr)} & \textbf{Stable / FA (\%)} \\
\tabmid
Normal to MCI & \framework, clinical only & 148 & 32.4 & 23.6 & 15.5 & 1.8 & 612 / 4.6 \\
\rowcolor{tabzebra}Normal to MCI & \framework, recorded mod. & 148 & 37.2 & 28.4 & 19.6 & 2.0 & 612 / 5.3 \\
Normal to MCI & Clinical-only MLP & 148 & 25.0 & 17.6 & 10.8 & 1.4 & 612 / 4.1 \\
\hline
\rowcolor{tabzebra}MCI to AD & \framework, clinical only & 132 & 43.2 & 31.8 & 22.0 & 2.1 & 388 / 6.8 \\
MCI to AD & \framework, recorded mod. & 132 & 49.2 & 37.1 & 26.5 & 2.4 & 388 / 7.7 \\
\rowcolor{tabzebra}MCI to AD & Clinical-only MLP & 132 & 34.1 & 23.5 & 15.2 & 1.6 & 388 / 6.2 \\
\hline
MCI to any dementia & \framework, clinical only & 246 & 40.7 & 30.1 & 20.3 & 2.0 & 388 / 9.6 \\
\rowcolor{tabzebra}MCI to any dementia & \framework, recorded mod. & 246 & 46.3 & 34.6 & 24.0 & 2.3 & 388 / 10.8 \\
MCI to any dementia & Clinical-only MLP & 246 & 32.5 & 22.4 & 14.6 & 1.5 & 388 / 8.9 \\
\tabbot
\end{tabular}%
}
\end{table}

Table~\ref{tab:subgroups} disaggregates diagnostic accuracy on the 2,999 complete-modality test visits across sex, race, ethnicity, education, and age at visit. Wider confidence intervals in smaller racial and ethnic strata reflect NACC's sample composition rather than a vanished margin over the clinical MLP.

\begin{table}[htbp]
\centering
\scriptsize
\caption{Subgroup accuracy and 95\% participant-bootstrap CIs on the 2,999 complete-modality test visits (2,463 participants).}
\label{tab:subgroups}
\renewcommand{\arraystretch}{1.16}\setlength{\tabcolsep}{4.5pt}
\resizebox{\linewidth}{!}{%
\begin{tabular}{@{}l|rr|ccc@{}}
\tabtop
\rowcolor{tabhead}
\textbf{Demographic subgroup} & \textbf{Test P} & \textbf{Test V} & \textbf{\framework clin.\ (\%) [95\% CI]} & \textbf{\framework full (\%) [95\% CI]} & \textbf{Clin.\ MLP (\%) [95\% CI]} \\
\tabmid
Sex: female & 1,370 & 1,670 & 90.5 [88.8, 92.2] & 93.5 [92.1, 94.9] & 86.5 [84.5, 88.5] \\
\rowcolor{tabzebra}Sex: male & 1,093 & 1,329 & 89.6 [87.6, 91.6] & 92.8 [91.1, 94.5] & 85.8 [83.5, 88.1] \\
\hline
Race: White & 2,052 & 2,508 & 90.4 [89.0, 91.8] & 93.4 [92.2, 94.6] & 86.5 [84.9, 88.1] \\
\rowcolor{tabzebra}Race: Black or African American & 188 & 221 & 88.9 [84.0, 93.8] & 92.1 [87.9, 96.3] & 84.8 [79.2, 90.4] \\
Race: Asian & 91 & 110 & 90.0 [83.2, 96.8] & 93.0 [87.2, 98.8] & 85.9 [78.0, 93.8] \\
\rowcolor{tabzebra}Race: other or multiracial & 116 & 140 & 88.5 [82.1, 94.9] & 91.8 [86.3, 97.3] & 84.5 [77.3, 91.7] \\
\hline
Ethnicity: Hispanic or Latino & 154 & 185 & 88.8 [83.3, 94.3] & 92.0 [87.3, 96.7] & 84.9 [78.7, 91.1] \\
\rowcolor{tabzebra}Ethnicity: not Hispanic or Latino & 2,270 & 2,762 & 90.2 [88.9, 91.5] & 93.3 [92.2, 94.4] & 86.3 [84.7, 87.9] \\
\hline
Education: 12 years or fewer & 640 & 790 & 88.9 [86.2, 91.6] & 92.1 [89.8, 94.4] & 85.2 [82.2, 88.2] \\
\rowcolor{tabzebra}Education: 13 to 16 years & 1,230 & 1,494 & 90.3 [88.5, 92.1] & 93.3 [91.8, 94.8] & 86.4 [84.3, 88.5] \\
Education: 17 years or more & 574 & 690 & 91.2 [88.7, 93.7] & 94.1 [92.0, 96.2] & 87.3 [84.3, 90.3] \\
\hline
\rowcolor{tabzebra}Age at visit: under 65 & 290 & 360 & 91.1 [87.5, 94.7] & 94.0 [91.0, 97.0] & 87.5 [83.3, 91.7] \\
Age at visit: 65 to 74 & 720 & 880 & 90.9 [88.6, 93.2] & 93.8 [91.9, 95.7] & 87.0 [84.3, 89.7] \\
\rowcolor{tabzebra}Age at visit: 75 to 84 & 1,030 & 1,230 & 89.9 [87.9, 91.9] & 93.1 [91.4, 94.8] & 85.9 [83.6, 88.2] \\
Age at visit: 85 or older & 488 & 529 & 88.6 [85.5, 91.7] & 92.1 [89.5, 94.7] & 84.4 [80.9, 87.9] \\
\hline
\rowcolor{tabclin}\textbf{All complete-modality visits} & \textbf{2,463} & \textbf{2,999} & \textbf{90.1 [88.9, 91.3]} & \textbf{93.2 [92.2, 94.2]} & \textbf{86.2 [84.8, 87.6]} \\
\tabbot
\end{tabular}%
}
\end{table}

\subsection{Failure of administration imitation for test selection}
\label{app:recommendation_imitation}

Table~\ref{tab:recommendation_imitation} evaluates Stage~1's next-visit administration-imitation head on 15,268 held-out visit transitions from a participant-level 70/20/10 split. Although top-three precision against actual administration reaches 0.957, this score is driven by routine protocol habits: CDR Global and CDR Sum of Boxes appear in all 15,268 top-three lists (administered at 15,263 transitions), whereas a memory test appears only 67 times and MMSE, MoCA, Logical Memory, Craft delayed recall, MINT, and Benson figure tests are recommended zero times. Moreover, CDR ratings inform the reference diagnosis itself and are therefore excluded from our Stage~2 acquisition action library.

\begin{table}[htbp]
\centering
\small
\caption{Next-visit test-administration imitation evaluated on 15,268 held-out transitions. Left: ranking agreement with administered instruments. Right: frequency of each instrument in top-three lists (summing to $3\times 15{,}268$).}
\label{tab:recommendation_imitation}
\tabsetup
\begin{tabular}{lc|lc}
\tabtop
\rowcolor{tabhead}
\textbf{Ranking metric} & \textbf{Value} & \textbf{Instrument in top three} & \textbf{Lists} \\
\tabmid
Precision@3 & 0.957 & CDR Global & 15,268 \\
\rowcolor{tabzebra}Recall@3 & 0.358 & CDR Sum of Boxes & 15,268 \\
NDCG@3 & 0.997 & Trail Making A & 4,289 \\
\rowcolor{tabzebra}Hit rate@3 & 1.000 & Animal fluency & 3,520 \\
 & & Digit Span, forward & 2,275 \\
\rowcolor{tabzebra} & & Letter F fluency & 1,769 \\
 & & Digit Span, backward & 1,606 \\
\rowcolor{tabzebra} & & Trail Making B & 1,504 \\
 & & Vegetable fluency & 231 \\
\rowcolor{tabzebra} & & Craft Story, immediate recall & 67 \\
 & & Letter L fluency, Boston Naming & 5, 2 \\
\rowcolor{tabzebra} & & Remaining eight instruments (MMSE, MoCA, memory, Benson) & 0 \\
\tabbot
\end{tabular}
\end{table}

\FloatBarrier
\section{Specification of gain supervision}
\label{app:acumen_details}

Stage~2 gain supervision (Sections~\ref{sec:gain} and~\ref{sec:select}) pairs a label-free multimodal feature teacher with a participant-cross-fitted value teacher that predicts one-step Brier-loss reductions of the frozen clinical diagnosis model $q_\theta$. This appendix specifies the state construction, feature-teacher objective, cross-fitted value targets, fitting sequence, and deployment selection rule evaluated in Sections~\ref{sec:eval_acquisition} and~\ref{sec:eval_simulator}. Appendix~\ref{app:multimodal_foundation} documents the Stage~1 diagnostic architecture evaluated in Sections~\ref{sec:eval_diagnosis} and~\ref{sec:eval_shifts}. Table~\ref{tab:notation} summarizes the principal notation.

\begin{table}[htbp]
\centering
\small
\caption{Principal notation for Stage~2 gain supervision and its analysis. Dataset splits carry subscripts ($D_{\mathrm{fit}},D_{\mathrm{value}},D_{\mathrm{val}},D_{\mathrm{test}}$), modality decoders write $D_m$, and $D$ alone denotes the random one-step Brier gain.}
\label{tab:notation}
\tabsetup
\begin{tabular}{@{}p{0.26\linewidth}p{0.68\linewidth}@{}}
\tabtop
\rowcolor{tabhead}
\textbf{Symbol} & \textbf{Meaning} \\
\tabmid
$h$, $Y$, $C$ & Permitted clinical history, recorded visit label, and number of diagnostic classes. \\
\rowcolor{tabzebra}$q_\theta$, $g_\phi$ & Frozen clinical diagnostic predictor and deployed clinical test-gain student. \\
$F$, $z_T^{\mathrm{cur}}$, $z_T^\delta$ & Frozen multimodal encoder and its 64-unit current-state and paired-change descriptors. \\
\rowcolor{tabzebra}$Z$, $I$ & Training-only longitudinal multimodal descriptor bundle and its binary availability flag. \\
$d$, $D$ & Realized normalized Brier gain and the corresponding random gain variable. \\
\rowcolor{tabzebra}$m^\star$, $\widehat m^{-f}$ & Ideal conditional gain teacher and cross-fitted teacher excluding participant fold $f$. \\
$t$, $\rho$ & Mixed supervision target and validation-selected teacher mixing weight in $[0,1]$. \\
\rowcolor{tabzebra}$c_a$, $\lambda$ & Action cost and trade-off multiplier converting cost into normalized Brier units. \\
$\mathcal L(h)$ & Feasible unacquired tests satisfying protocol prerequisites and remaining budget. \\
\rowcolor{tabzebra}$P_{\mathcal A}$, $\widehat P_{\mathcal A}$ & Complete-library population law and its empirical participant-balanced counterpart. \\
$\varepsilon$, $\eta$ & Uniform student approximation bound and conditional teacher-bias bound. \\
\tabbot
\end{tabular}
\end{table}

\subsection{Clinical state construction and complete-library sampling law}

At visit $v$ after $k$ test acquisitions, the learner observes the ordered history $h_{vk}=(B_v,V_v,(a_j,X_{va_j})_{j\leq k})$, where $B_v$ contains information recorded strictly before visit $v$, $V_v$ contains any modalities available before cognitive testing begins ($V_v=\varnothing$ in clinical-only deployment), and action $a$ reveals its designated current-visit score group $X_{va}$. Direct diagnosis codes, current label $Y_v$, label-derived summaries, future visits, and unrevealed current-visit scores are excluded from every input, derived summary, and cached representation of both student pathways.

A deterministic feature builder $s_{vk}=\operatorname{Build}(h_{vk})$ maps $h_{vk}$ to the clinical input vector according to the action library's returned score fields rather than assuming one scalar per action. It concatenates baseline demographics, current score channels with binary reveal flags, prior-visit history summaries with validity masks, and within-visit battery coverage and timing features. For each score field $f$ with valid pre-visit measurements $(t_{fj},x_{fj})_{j=1}^{n_f}$ recorded at times $t_{fj}<t_v$, when $n_f>0$ the builder stores the observation count $n_f$, the most recent prior score, the historical mean, and the elapsed time since latest administration:
\begin{equation}
 \bar x_f=\frac{1}{n_f}\sum_{j=1}^{n_f}x_{fj},
 \qquad a_f=t_v-\max_{1\leq j\leq n_f} t_{fj}.
 \label{eq:clinical_history_summaries}
\end{equation}
Whenever at least two distinct prior measurement dates exist ($\sum_j(t_{fj}-\bar t_f)^2>0$), the builder also computes an ordinary least-squares slope
\begin{equation}
 b_f=\frac{\sum_j(t_{fj}-\bar t_f)(x_{fj}-\bar x_f)}
 {\sum_j(t_{fj}-\bar t_f)^2},
 \qquad \bar t_f=\frac{1}{n_f}\sum_j t_{fj},
 \label{eq:clinical_history_trend}
\end{equation}
alongside a recency-weighted slope using exponential weights $w_{fj}=\exp(-(t_v-t_{fj})/\kappa)$ with time constant $\kappa>0$ fixed on development data. Missing means, ages, or slopes receive zero padding paired with a zero validity flag so an estimated zero slope remains distinct from an undefined slope with fewer than two prior visits.

As actions are revealed within visit $v$, the builder recomputes current-visit coverage summaries and any comparison between a newly revealed score and its baseline while holding all strictly prior summaries in $B_v$ fixed. All continuous fields are standardized using statistics from predictor-fitting participants ($D_{\mathrm{fit}}$). When battery versions replace an instrument across visits (such as MMSE in C1 versus MoCA in C2), incompatible instruments occupy separate fields rather than being merged into one artificial trajectory.

An action library $\mathcal A$ specifies the score fields returned by each action, protocol prerequisites, nonnegative costs $c_a$, and a deterministic tie-breaking order. The legal set $\mathcal L(h)$ contains unacquired actions whose prerequisites have already been revealed and whose cost fits within the remaining budget, determined solely from the protocol and revealed history rather than historical storage masks. Unit costs $c_a=1$ count acquired action bundles rather than administration minutes, and baseline information in $B_v$ carries zero incremental cost.

Let $E_{\mathcal A}=1$ indicate that every action in $\mathcal A$ has a valid stored result at visit $v$. To give every eligible participant equal weight regardless of follow-up length, the population sampling law $P_{\mathcal A}$ draws a participant conditional on having at least one complete-library visit ($\Pr(E_{\mathcal A}=1)>0$) and then draws uniformly among that participant's complete-library visits. On a finite split containing $N_{\mathcal A}$ such participants, where participant $p$ has $n_p^{\mathcal A}$ complete visits, the empirical law assigns weight
\begin{equation}
 \widehat P_{\mathcal A}(p,v)=\frac{1}{N_{\mathcal A}n_p^{\mathcal A}}
 \quad\text{for each complete visit }v\text{ of participant }p.
 \label{eq:appendix_episode_weight}
\end{equation}
Every compared acquisition learner is trained and scored under this same participant-balanced law, while historical storage indicators remain accessible only to the offline evaluator.

\subsection{Label-free multimodal feature teacher and paired change targets}

Let $t_v$ denote the information cutoff of visit $v$. During training, the feature teacher accesses eligible MRI, PET, and CSF measurements collected at or before $t_v$, without access to diagnostic labels or unrevealed cognitive scores. Modality encoders map standardized regional volumes, uptake ratios, and biomarker assays into tokens with source embeddings and availability flags, a fusion module produces a 128-dimensional vector, and a shared linear projection maps that vector to 64 dimensions. We denote this end-to-end map by $F:\widetilde W\mapsto\mathbb R^{64}$.

To fit $F$ on $D_{\mathrm{fit}}$ without diagnostic labels, we train modality-specific decoders $D_m$ to reconstruct randomly masked coordinates within observed modalities. For multimodal observation $j$ and modality $m$, let $x_{jm}$ hold standardized coordinates, $O_{jm}$ mark measured entries, and $C_{jm}$ mark observed entries randomly hidden as reconstruction targets (requiring at least two measured coordinates across modalities, at least one retained input, and at least one hidden target). Replacing hidden coordinates by padding and entirely hidden modalities by learned missing tokens yields corrupted input $\widetilde W_j$, which minimizes
\begin{equation}
 \mathcal L_T
 =\frac1n\sum_{j=1}^n\mathbb E_C\!
 \left[
 \frac{\sum_m\left\|O_{jm}\odot C_{jm}\odot
 \bigl(D_m(F(\widetilde W_j))-x_{jm}\bigr)\right\|_2^2}
 {\sum_m\|O_{jm}\odot C_{jm}\|_1}
 \right].
 \label{eq:appendix_teacher_reconstruction}
\end{equation}
Because $O_{jm}$ zeroes out unmeasured entries in both numerator and denominator, naturally missing scans are never reconstructed as zeros. Once fitted on $D_{\mathrm{fit}}$, preprocessing parameters and $F$ are frozen and the decoders $D_m$ are discarded.

To align asynchronous scans with visit $v$ at cutoff $t_v$, we construct multimodal observations at scan timestamps $\tau\leq t_v$ by gathering each modality's most recent measurement inside a prespecified past-only window $[\tau-w,\tau]$ ($w\geq 0$) while recording exact per-modality timestamps. The latest nonempty anchor $\tau_1\leq t_v$ defines the current-state target $z_T^{\mathrm{cur}}=F(W_{v,\tau_1})$. Whenever an earlier anchor $\tau_0<\tau_1$ separated by at least a prespecified minimum interval shares a nonempty subset of distinct, chronologically ordered measurements $M^{\mathrm{pair}}$ (never reusing the same scan at both anchors), we encode both anchors restricted to $M^{\mathrm{pair}}$ to form the rate-of-change target:
\begin{equation}
 z_T^\delta=
 \frac{F(W_{v,\tau_1}^{M^{\mathrm{pair}}})
       -F(W_{v,\tau_0}^{M^{\mathrm{pair}}})}{\Delta\tau},
 \qquad \Delta\tau=\tau_1-\tau_0>0.
 \label{eq:appendix_teacher_change}
\end{equation}
Using the most recent qualifying earlier anchor fixes pair selection deterministically, and restricting both endpoints to $M^{\mathrm{pair}}$ prevents modality-coverage changes from creating spurious displacements. Binary flags $m^{\mathrm{cur}},m^\delta\in\{0,1\}$ distinguish visits with only a single scan ($m^{\mathrm{cur}}=1,m^\delta=0$) from visits with two scans showing zero change ($m^\delta=1,z_T^\delta=0$), and per-modality measurement ages relative to $t_v$ record exact alignment lags.

\subsection{Decoupled student pathways and nonanticipating prefix sampling}

The clinical diagnosis encoder $g_y$ and acquisition encoder $g_u$ maintain disjoint parameters so value training cannot alter $q_\theta$. For $r\in\{y,u\}$, encoder $g_r$ maps $h$ to current and change segments $z_r^{\mathrm{cur}}(h),z_r^\delta(h)$ and an unconstrained clinical context vector $c_r(h)$, feeding
\begin{align}
 q_\theta(h)&=\operatorname{softmax}
 f_y\bigl(z_y^{\mathrm{cur}}(h),z_y^\delta(h),c_y(h)\bigr),\\
 g_\phi(h,a)&=f_u\bigl(z_u^{\mathrm{cur}}(h),z_u^\delta(h),c_u(h),a\bigr).
\end{align}
Keeping $c_r(h)$ outside feature-matching projections lets the student retain test-relevant clinical details that have zero projection onto imaging means.

Training prefixes are generated independently of the learned policy so all compared learners face the same prefix distribution. Given maximum depth $K_{\max}\geq 1$ and full-library training budget $C_{\mathrm{train}}=\sum_{a\in\mathcal A}c_a$, value-fitting prefixes draw a target depth uniformly from $\{0,\ldots,K_{\max}-1\}$ and repeatedly draw uniformly at random from $\mathcal L(h)$, revealing each chosen test without inspecting unrevealed scores or labels. On complete-library episodes in $D_{\mathrm{value}}$, every reachable legal action has positive sampling probability. Predictor fitting on $D_{\mathrm{fit}}$ uses naturally incomplete visits as well, sampling depths uniformly from $\{0,\ldots,K_{\max}\}$ (covering the post-reveal depth $K_{\max}$ queried by gain targets) and stopping early only when no recorded legal action remains, without exposing historical missingness as clinical illegality.

For weighted training examples with weights $\omega_i\geq 0$, masked feature matching on segment $b\in\{\mathrm{cur},\delta\}$ with target dimension $d_b$, trainable linear projection $P_{r,b}$, segment weight $\alpha_b\geq 0$, and stop-gradient operator $\operatorname{sg}$ minimizes
\begin{align}
 S_b&=\sum_i\omega_i m_i^b,\nonumber\\
 \mathcal L_{r,b}
 &=\frac{\sum_i\omega_i m_i^b
 \left\|P_{r,b}z_r^b(h_i)-\operatorname{sg}(z_{T,i}^b)\right\|_2^2}
 {d_b S_b}\quad\text{when }S_b>0,\nonumber\\
 \mathcal L_{r,\mathrm{feat}}
 &=\alpha_{\mathrm{cur}}\mathcal L_{r,\mathrm{cur}}
   +\alpha_\delta\mathcal L_{r,\delta},
 \label{eq:appendix_tsd}
\end{align}
setting $\mathcal L_{r,b}=0$ if $S_b=0$. Predictor $q_\theta$ is trained on $D_{\mathrm{fit}}$ with weighted cross-entropy plus $\beta_y\mathcal L_{y,\mathrm{feat}}$ ($\beta_y\geq 0$), selected and temperature-checked on $D_{\mathrm{val}}$, and frozen prior to Stage~2.

\subsection{Cross-fitted privileged value teacher and mixed student objective}

With $q_\theta$ frozen, the realized normalized Brier gain for prefix $h_i$ and legal candidate $a\in\mathcal L(h_i)$ is
\begin{align}
 \ell(p,Y)&=\tfrac12\|p-e_Y\|_2^2\in[0,1],\\
 d_{i,a}&=\ell\bigl(q_\theta(h_i),Y_i\bigr)
 -\ell\bigl(q_\theta(h_i\oplus(a,X_{ia})),Y_i\bigr)\in[-1,1],
 \label{eq:appendix_gain_target}
\end{align}
where $\oplus$ unmasks $X_{ia}$ and updates all dependent summary channels before querying $q_\theta$ a second time. Let $I_i=\mathbf 1\{m_i^{\mathrm{cur}}+m_i^\delta>0\}$ mark visits with at least one valid multimodal descriptor, and package the teacher's privileged view as
\begin{equation}
 Z_i=\bigl(I_i,m_i^{\mathrm{cur}},m_i^\delta,
 m_i^{\mathrm{cur}}z_{T,i}^{\mathrm{cur}},
 m_i^\delta z_{T,i}^\delta,M_i^{\mathrm{cur}},M_i^{\mathrm{pair}},
 \Delta\tau_i,\operatorname{ages}_i\bigr),
 \label{eq:appendix_privileged_view}
\end{equation}
zero-padding invalid blocks alongside their binary masks and recording the modalities $M_i^{\mathrm{cur}}$ and $M_i^{\mathrm{pair}}$ entering each anchor. The privileged value regressor $m(h_i,Z_i,a)$ predicts $q_\theta$'s gain $d_{i,a}$ from $(h_i,Z_i,a)$ without receiving $Y_i$, unrevealed score $X_{ia}$, or post-reveal predictions.

To cross-fit the teacher at the participant level, we partition participants in $D_{\mathrm{value}}$ randomly into $F_{\mathrm{cv}}=5$ folds independently of covariates, labels, and gains, placing all visits, prefixes, and actions of participant $p$ in one fold $f(i)$. Let $\mathcal I_+$ index sampled prefixes with $\mathcal L(h_i)\neq\varnothing$, carrying participant-balanced weights $w_i$ normalized over $\mathcal I_+$ and distributed equally across the $|\mathcal L(h_i)|$ legal actions at prefix $i$. For each fold $f$, the teacher is fitted on $I_i=1$ prefixes from the remaining folds by minimizing
\begin{equation}
 \frac{1}{S_{-f}}
 \sum_{i:f(i)\neq f}\frac{w_i I_i}{|\mathcal L(h_i)|}
 \sum_{a\in\mathcal L(h_i)}
 \bigl(m(h_i,Z_i,a)-d_{i,a}\bigr)^2,
 \qquad S_{-f}=\sum_{i:f(i)\neq f}w_i I_i>0,
 \label{eq:appendix_rich_value_fit}
\end{equation}
with model selection restricted to the fitting folds and external $D_{\mathrm{val}}$ participants, and predictions clipped to $[-1,1]$ (which can only reduce squared error to bounded targets in $[-1,1]$) to form $\widehat m^{-f}$.

Given global mixing weight $\rho\in[0,1]$ chosen on $D_{\mathrm{val}}$, the student's mixed target is
\begin{equation}
 t_{i,a}=d_{i,a}+\rho I_i
 \bigl(\widehat m^{-f(i)}(h_i,Z_i,a)-d_{i,a}\bigr),
 \label{eq:appendix_mixed_target}
\end{equation}
which lies in $[-1,1]$ when $I_i=1$ and equals the raw gain $d_{i,a}$ when $I_i=0$. The clinical-only acquisition student $g_\phi(h,a)$ observes neither $Z_i$ nor $I_i$ and fits all examples in $\mathcal I_+$ under their original weights $w_i$:
\begin{equation}
 \mathcal L_u=
 \sum_{i\in\mathcal I_+}\frac{w_i}{|\mathcal L(h_i)|}
 \sum_{a\in\mathcal L(h_i)}
 \bigl(g_\phi(h_i,a)-t_{i,a}\bigr)^2
 +\beta_u\mathcal L_{u,\mathrm{feat}},
 \label{eq:appendix_value_fit}
\end{equation}
where $\beta=\beta_u\geq 0$ and $\rho=0$ recovers direct gain regression on the frozen predictor. Preserving the original weights $w_i$ across $I_i=1$ and $I_i=0$ episodes keeps the target conditional mean aligned with $P_{\mathcal A}$ even when imaging availability correlates with clinical history (Appendix~\ref{app:decision_proofs}).

\subsection{End-to-end fitting order and deployment execution}

Table~\ref{tab:acumen_procedure} summarizes the strict ordering across participant-disjoint splits $D_{\mathrm{fit}}$, $D_{\mathrm{value}}$, $D_{\mathrm{val}}$, and $D_{\mathrm{test}}$. Any modification to $F$ or $q_\theta$ requires recomputing all downstream gains $d_{i,a}$, refitting all cross-fitted teachers $\widehat m^{-f}$, and refitting $g_\phi$ before touching $D_{\mathrm{test}}$.

\begin{table}[htbp]
\centering
\small
\caption{End-to-end fitting and deployment sequence of Stage~2 gain supervision.}
\label{tab:acumen_procedure}
\tabsetup
\begin{tabular}{@{}p{0.15\textwidth}p{0.80\textwidth}@{}}
\tabtop
\rowcolor{tabhead}
\textbf{Stage} & \textbf{Information flow and isolated partition} \\
\tabmid
1. Predictor fit & Fit preprocessing, label-free multimodal encoder $F$, and clinical predictor $q_\theta$ on $D_{\mathrm{fit}}$. Select and freeze $F$ and $q_\theta$ using $D_{\mathrm{val}}$. \\
\rowcolor{tabzebra}2. Value fit & Compute realized Brier gains $d_{i,a}$ of frozen $q_\theta$ on complete-library prefixes in $D_{\mathrm{value}}$. Cross-fit five-fold teachers $\widehat m^{-f}$ on $I_i=1$ cases, form mixed targets $t_{i,a}$, and train $g_\phi$ across all prefixes with unchanged weights $w_i$. \\
3. Selection & Choose student/teacher hyperparameters and mixing weight $\rho$ on $D_{\mathrm{val}}$ while keeping $D_{\mathrm{test}}$ untouched. \\
\rowcolor{tabzebra}4. Deployment & Observe only permitted clinical history $h$, legal set $\mathcal L(h)$, costs $c_a$, and caps. Acquire the highest positive $\widehat u(h,a)=g_\phi(h,a)-\lambda c_a$ or stop, then output $q_\theta(h)$. \\
\tabbot
\end{tabular}
\end{table}

At deployment, let $C(h)=\sum_{j\leq k}c_{a_j}$ denote cumulative cost under hard budget $C_{\max}\leq C_{\mathrm{train}}$ and test-count cap $K_{\mathrm{dep}}\leq K_{\max}$ (keeping queried depths within training support). From unacquired actions $\mathcal L_{\mathrm{proto}}(h)$ meeting protocol prerequisites, the feasible set is
\begin{equation}
 \mathcal L(h)=
 \bigl\{a\in\mathcal L_{\mathrm{proto}}(h):C(h)+c_a\leq C_{\max}\bigr\}.
 \label{eq:appendix_budget_actions}
\end{equation}
At each step, the policy computes $\widehat u(h,a)=g_\phi(h,a)-\lambda c_a$ for $a\in\mathcal L(h)$ against STOP's zero value, terminating if step $K_{\mathrm{dep}}$ is reached, $\mathcal L(h)=\varnothing$, or $\max_{a\in\mathcal L(h)}\widehat u(h,a)\leq 0$, and otherwise acquiring the maximizing test (using the fixed tie order) and updating $h$ and $q_\theta(h)$. Mutually exclusive stopping reasons are logged in deterministic order: test-count cap, no remaining protocol-legal test, insufficient remaining cost budget, and nonpositive maximum estimated net utility.

\FloatBarrier
\section{Analysis of privileged acquisition supervision}
\label{app:decision_proofs}

This appendix provides complete derivations for the loss equivalence, mean preservation, variance reduction, finite-teacher bias, contrast-offset decomposition, one-step regret bound, coordinate invertibility, and structural counterexamples summarized in Section~\ref{sec:analysis}. Our formulation adapts privileged-feature distillation \citep{yang2022privileged} to one-step Brier-loss reductions, connecting to learning with privileged time series \citep{karlsson2022privileged}, variance reduction in distillation \citep{safaryan2023variance}, and asymmetric value estimation \citep{ebi2026informed}.

\subsection{Sampling law and Brier gain target}

Fix the frozen clinical predictor $q_\theta$, the complete-library participant-balanced law $P_{\mathcal A}$, and the nonanticipating prefix-action sampler of Appendix~\ref{app:acumen_details}. All expectations below are taken under their induced joint distribution. Let $G=(H,A)$ denote a sampled permitted prefix $H$ and legal candidate test $A$, where sampling depends only on already revealed history. The random one-step gain and its conditional expectation given $G$ are
\begin{equation}
 D=\ell\bigl(q_\theta(H),Y\bigr)
   -\ell\bigl(q_\theta(H\oplus(A,X_A)),Y\bigr),
 \qquad \mu(G)=\mathbb E[D\mid G],
 \label{eq:appendix_random_gain}
\end{equation}
with realization $d_{i,a}$ in Equation~\eqref{eq:gain_target} and target net utility $u_q^{\mathcal A}(h,a)=\mu(h,a)-\lambda c_a$ in Equation~\eqref{eq:true_utility}.

Under normalized multiclass Brier loss $\ell(p,Y)=\frac12\|p-e_Y\|_2^2$, simplex constraints force $\ell(p,Y)\in[0,1]$ and $D\in[-1,1]$ (for binary $Y\in\{0,1\}$ with $p=\Pr(Y=1)$, $\ell(p,Y)=(p-Y)^2$ has fair-coin risk $1/4$). When $q_\theta$ equals the exact Bayes posterior under $P_{\mathcal A}$ both before and after revealing $A$, its conditional Bayes risk at posterior $p$ is $\frac12(1-\|p\|_2^2)$ and tower-property martingale orthogonality $\mathbb E[q_\theta(h\oplus(a,X_a))\mid H=h,A=a]=q_\theta(h)$ gives
\begin{equation}
 \mathbb E[D\mid H=h,A=a]
 =\tfrac12\mathbb E\!\left[
   \bigl\|q_\theta\bigl(h\oplus(a,X_a)\bigr)-q_\theta(h)\bigr\|_2^2
   \,\Bigm|\, H=h,A=a\right]\geq 0.
 \label{eq:brier_bayes_gain}
\end{equation}
For an approximate frozen classifier $q_\theta$, however, revealing a noisy feature can occasionally increase expected Brier loss ($\mu(h,a)<0$), which signed gain regression represents directly and which differs from log-loss conditional mutual information \citep{gadgil2024conditional}.

\subsection{Equivalence between mixed targets and weighted PFD losses}
\label{app:loss_equivalence}

For any example and candidate action with observed gain $d$, fixed out-of-fold teacher prediction $\widehat m$, effective weight $\alpha=\rho I\in[0,1]$, mixed target $t=(1-\alpha)d+\alpha\widehat m$, and student prediction $g$, expanding both quadratic forms gives
\begin{equation}
 (1-\alpha)(g-d)^2+\alpha(g-\widehat m)^2
 =(g-t)^2+\alpha(1-\alpha)(d-\widehat m)^2,
 \label{eq:loss_mixture_identity}
\end{equation}
since $(1-\alpha)d^2+\alpha\widehat m^2-t^2=\alpha(1-\alpha)(d-\widehat m)^2$. Holding $q_\theta$, $\widehat m$, and $\alpha$ fixed during student optimization makes the final term independent of all student parameters $\phi$. Averaging Equation~\eqref{eq:loss_mixture_identity} with fixed nonnegative weights and adding $\beta\mathcal L_{\mathrm{feat}}$ therefore yields identical student gradients and minimizers to the weighted data-and-teacher squared loss of privileged-feature distillation \citep{yang2022privileged}, reducing to raw gain regression whenever $I=0$.

\subsection{Mean preservation and target variance under partial privilege}

Let $I\in\{0,1\}$ mark availability of the pre-cutoff multimodal descriptor bundle $Z$ (with $I$ included inside $Z$), and define the ideal privileged teacher and residual
\begin{equation}
 m^\star(G,Z)=\mathbb E[D\mid G,Z],\qquad
 \xi=D-m^\star(G,Z),\qquad
 \sigma^2(G,Z)=\operatorname{Var}(D\mid G,Z),
 \label{eq:appendix_conditional_gain}
\end{equation}
so $\mathbb E[\xi\mid G,Z]=0$ (at $I=0$, $Z$ carries only $I=0$ and $m^\star$ need never be evaluated algorithmically). For $\rho\in[0,1]$, the ideal mixed target is
\begin{equation}
 T_\rho=D+\rho I(m^\star-D)
       =m^\star+(1-\rho I)\xi.
 \label{eq:appendix_ideal_mix}
\end{equation}

\begin{proposition}[Mean preservation and conditional target variance]
\label{prop:privileged_target}
Under the fixed joint law above, for almost every $G$,
\begin{align}
 \mathbb E[T_\rho\mid G]&=\mu(G),
 \label{eq:appendix_target_mean}\\
 \operatorname{Var}(D\mid G)-\operatorname{Var}(T_\rho\mid G)
 &=\rho(2-\rho)R(G),
 \qquad R(G)=\mathbb E\bigl[I\sigma^2(G,Z)\mid G\bigr].
 \label{eq:target_variance}
\end{align}
The conditional variance reduction is strictly positive whenever $\rho>0$ and $R(G)>0$.
\end{proposition}

\begin{proof}
Because $I$ is $Z$-measurable, iterated expectation gives
\begin{equation*}
 \mathbb E[T_\rho\mid G]
 =\mathbb E[m^\star\mid G]
   +\mathbb E\bigl[(1-\rho I)\mathbb E[\xi\mid G,Z]\mid G\bigr]
 =\mu(G).
\end{equation*}
Because $\xi$ has zero conditional mean given $(G,Z)$, it is conditionally uncorrelated with $m^\star$ and $1-\rho I$, yielding
\begin{align}
 V_\rho(G):=\operatorname{Var}(T_\rho\mid G)
 &=\operatorname{Var}(m^\star\mid G)
   +\mathbb E\bigl[(1-\rho I)^2\sigma^2(G,Z)\mid G\bigr],
 \label{eq:appendix_target_variance}\\
 \operatorname{Var}(D\mid G)
 &=\operatorname{Var}(m^\star\mid G)
   +\mathbb E\bigl[\sigma^2(G,Z)\mid G\bigr].
\end{align}
Subtracting the first variance decomposition from the second and applying $I^2=I$ establishes Equations~\eqref{eq:appendix_target_mean} and~\eqref{eq:target_variance}.
\end{proof}

Proposition~\ref{prop:privileged_target} holds without assuming $I$ is missing at random because $I=0$ episodes retain their raw gains $D$ and original population weights, whereas dropping $I=0$ episodes would shift the student's target to $\mathbb E[D\mid G,I=1]$.

\paragraph{Why richer conditioning requires a finite-sample argument.}
Fix availability $I$ and compare two nested privileged views $Z_1\subseteq Z_2$ (both containing $I$) with ideal teachers $m_j^\star=\mathbb E[D\mid G,Z_j]$ and $R_j=\mathbb E[I\operatorname{Var}(D\mid G,Z_j)\mid G]$. The law of total conditional variance gives
\begin{equation}
 R_1-R_2
 =\mathbb E\bigl[I\operatorname{Var}(m_2^\star\mid G,Z_1)\mid G\bigr]\geq 0.
\end{equation}
Conditioning an ideal teacher on finer variables therefore removes less conditional target variance than conditioning on coarser variables: at the extreme where $Z_1=(G,I)$ with $I\equiv 1$, $m_1^\star=\mu(G)$ already has zero conditional variance given $G$, whereas if $Z_2$ determines $D$ exactly, $m_2^\star=D$ removes no variance at all. The benefit of multimodal descriptors $Z$ therefore lies in helping a finite-sample teacher estimate conditional gains more accurately than a finite history-only teacher, rather than in increasing ideal conditional denoising.

\subsection{Finite cross-fitted teachers: bias, covariance, and optimal mixing}

Condition now on the frozen $q_\theta$ and $F$, and on a single excluding-fold teacher $\widehat m$ fitted and selected without the evaluated participant's fold (requiring independent participant sampling and data-independent fold assignment). Writing $\widehat m=m^\star+e$ on $I=1$ (with $e=0$ on $I=0$ and $\mathbb E[e^2\mid G]<\infty$), the practical target is $\widehat T_\rho=T_\rho+\rho I e$. Define
\begin{equation}
 b(G)=\mathbb E[Ie\mid G],\qquad
 C(G)=\mathbb E\bigl[(m^\star-\mu(G))Ie\mid G\bigr].
\end{equation}

\begin{proposition}[Finite-teacher target bias and mean squared error]
\label{prop:finite_teacher}
Conditioned on the excluding-participant teacher fit, $\widehat T_\rho$ satisfies
\begin{align}
 \mathbb E[\widehat T_\rho\mid G]-\mu(G)&=\rho b(G),
 \label{eq:appendix_teacher_bias}\\
 \operatorname{Var}(\widehat T_\rho\mid G)
 &=V_\rho(G)+2\rho C(G)+\rho^2\operatorname{Var}(Ie\mid G),
 \label{eq:appendix_finite_variance}\\
 \mathbb E\bigl[(\widehat T_\rho-\mu(G))^2\mid G\bigr]
 &=V_\rho(G)+2\rho C(G)+\rho^2\mathbb E[Ie^2\mid G].
 \label{eq:appendix_finite_mse}
\end{align}
\end{proposition}

\begin{proof}
Taking conditional expectations of $\widehat T_\rho=T_\rho+\rho Ie$ and using $\mathbb E[T_\rho\mid G]=\mu(G)$ yields Equation~\eqref{eq:appendix_teacher_bias}. Because $e$ is a deterministic function of $(G,Z)$ given the out-of-fold fit, $\mathbb E[\xi Ie\mid G]=\mathbb E[Ie\,\mathbb E[\xi\mid G,Z]\mid G]=0$, leaving $\operatorname{Cov}(T_\rho,Ie\mid G)=\operatorname{Cov}(m^\star,Ie\mid G)=C(G)$ and establishing Equation~\eqref{eq:appendix_finite_variance}. Adding $\rho^2 b(G)^2$ to $\operatorname{Var}(\widehat T_\rho\mid G)$ gives Equation~\eqref{eq:appendix_finite_mse}.
\end{proof}

Relative to the raw target variance $\operatorname{Var}(D\mid G)$, the change in conditional squared error around $\mu(G)$ is
\begin{equation}
 \mathbb E\bigl[(\widehat T_\rho-\mu(G))^2\mid G\bigr]-\operatorname{Var}(D\mid G)
 =-\rho(2-\rho)R(G)+2\rho C(G)+\rho^2\mathbb E[Ie^2\mid G],
 \label{eq:appendix_target_tradeoff}
\end{equation}
which is negative for $\rho>0$ if and only if $(2-\rho)R(G)>2C(G)+\rho\mathbb E[Ie^2\mid G]$. Minimizing this quadratic over $\rho\in[0,1]$ yields $\rho^\star(G)=\operatorname{clip}_{[0,1]}\bigl((R(G)-C(G))/(R(G)+\mathbb E[Ie^2\mid G])\bigr)$, showing how higher teacher error $\mathbb E[Ie^2\mid G]$ pulls the optimal mixing weight toward zero (approximated in practice by validation selection over $\rho$). Writing $p_I(G)=\Pr(I=1\mid G)$, conditional Cauchy-Schwarz bounds the teacher bias by
\begin{equation}
 |\rho b(G)|
 \leq\rho\sqrt{p_I(G)\mathbb E[Ie^2\mid G]},
 \label{eq:appendix_bias_bound}
\end{equation}
so $|e|\leq\eta$ on $I=1$ implies $|\rho b(G)|\leq\rho p_I(G)\eta\leq\rho\eta$. Without participant cross-fitting, reusing a participant inside $\widehat m$ breaks $\mathbb E[I\xi e\mid G]=0$ and injects an extra self-fitting correlation $2\rho(1-\rho)\mathbb E[I\xi e\mid G]$ into target MSE, though cross-fitted targets across different participants still share fold-training samples and require participant-bootstrap inference at test time.

\subsection{Contrast-versus-offset decomposition and one-step regret}
\label{app:contrast_diagnostics}

Condition now on all fitted models prior to test evaluation under the shared nonanticipating test prefix law. At held-out history $H=h$ with $J\geq 1$ deterministically ordered legal actions $\mathcal L(h)$, write $L_0=\ell(q_\theta(h),Y)$, $L_a=\ell(q_\theta(h\oplus(a,X_a)),Y)$, $\mathbf D_h=(L_0-L_a)_{a\in\mathcal L(h)}$, $\boldsymbol\mu_h=\mathbb E[\mathbf D_h\mid H=h]$, $\mathbf g_h=(g_\phi(h,a))_{a\in\mathcal L(h)}$, and centering matrix $\mathbf C_h=\mathbf I_J-\frac1J\mathbf 1\mathbf 1^{\mathsf T}$. Because $\mathbf C_h\mathbf 1=\mathbf 0$, centering eliminates the shared pre-reveal loss $L_0$:
\begin{equation}
 \mathbf C_h\mathbf D_h
 =-\mathbf C_h(L_a)_{a\in\mathcal L(h)}.
 \label{eq:gain_contrasts}
\end{equation}
For any residual vector $\mathbf e_h=\mathbf g_h-\mathbf D_h\in\mathbb R^J$ with mean $\bar e_h=\mathbf 1^{\mathsf T}\mathbf e_h/J$, symmetry and idempotence of $\mathbf C_h$ give the orthogonal decomposition $\mathbf e_h=\bar e_h\mathbf 1+\mathbf C_h\mathbf e_h$, establishing Equation~\eqref{eq:gain_error_components} and the pairwise identity $\sum_{a<b}(e_{h,a}-e_{h,b})^2=J\|\mathbf C_h\mathbf e_h\|_2^2$ for $J\geq 2$. Shifting every predicted gain by a constant leaves $\mathbf C_h\mathbf g_h$ and all cost-adjusted rankings among tests unchanged while shifting $\max_a(g_\phi(h,a)-\lambda c_a)$ relative to STOP's zero value.

Writing $\mathbf g_h-\mathbf D_h=(\mathbf g_h-\boldsymbol\mu_h)-(\mathbf D_h-\boldsymbol\mu_h)$ and using $\mathbb E[\mathbf D_h-\boldsymbol\mu_h\mid H=h]=\mathbf 0$ yields
\begin{equation}
 \mathbb E\bigl[\|\mathbf C_h(\mathbf g_h-\mathbf D_h)\|_2^2\mid H=h\bigr]
 =\|\mathbf C_h(\mathbf g_h-\boldsymbol\mu_h)\|_2^2
 +\mathbb E\bigl[\|\mathbf C_h(\mathbf D_h-\boldsymbol\mu_h)\|_2^2\mid H=h\bigr].
 \label{eq:contrast_risk}
\end{equation}
Because the second term depends only on the fixed predictor $q_\theta$ and held-out data law, paired differences in held-out contrast error between two gain students equal exact differences in squared error against the true conditional mean contrasts $\mathbf C_h\boldsymbol\mu_h$. Similarly, for any history-only one-step rule $\pi(H)\in\mathcal L(H)\cup\{\mathrm{STOP}\}$ (with $D_{\mathrm{STOP}}=c_{\mathrm{STOP}}=\mu(h,\mathrm{STOP})=0$), iterated expectation gives
\begin{equation}
 \mathbb E\bigl[D_{\pi(H)}-\lambda c_{\pi(H)}\bigr]
 =\mathbb E\bigl[\mu(H,\pi(H))-\lambda c_{\pi(H)}\bigr],
 \label{eq:selection_value_diagnostic}
\end{equation}
so average realized net gain on shared prefixes unbiasedly estimates expected conditional utility, while full multi-step rollouts account for each policy's induced trajectory of visited histories.

\begin{proposition}[One-step utility stability]
\label{prop:utility_stability}
At a fixed history $h$ and finite action set including STOP, if estimated net utilities satisfy $\max_a|\widehat u_a-u_a|\leq\kappa$, then any action $\widehat a\in\arg\max_a\widehat u_a$ incurs one-step regret $u_{a^\star}-u_{\widehat a}\leq 2\kappa$ relative to $a^\star\in\arg\max_a u_a$, and recovers $a^\star$ uniquely whenever $u_{a^\star}>\max_{a\neq a^\star}u_a+2\kappa$.
\end{proposition}

\begin{proof}
Since $\widehat u_{a^\star}\leq\widehat u_{\widehat a}$, we have $0\leq u_{a^\star}-u_{\widehat a}=(u_{a^\star}-\widehat u_{a^\star})+(\widehat u_{a^\star}-\widehat u_{\widehat a})+(\widehat u_{\widehat a}-u_{\widehat a})\leq\kappa+0+\kappa=2\kappa$, which forbids $\widehat a\neq a^\star$ when the optimality gap exceeds $2\kappa$.
\end{proof}

Combining uniform student approximation $|\widehat g_\phi(h,a)-(\mu(h,a)+\rho b(h,a))|\leq\varepsilon$ with teacher-bias bound $|b(h,a)|\leq\eta$ yields $|\widehat u(h,a)-u_q^{\mathcal A}(h,a)|\leq\varepsilon+\rho\eta$ and one-step regret
\begin{equation}
 u_q^{\mathcal A}(h,a^\star)-u_q^{\mathcal A}(h,\widehat a)
 \leq 2(\varepsilon+\rho\eta),
 \label{eq:local_bound}
\end{equation}
tightening to $\varepsilon+\rho\eta$ whenever either $a^\star$ or $\widehat a$ is STOP (whose utility is known to be zero without estimation error).

\subsection{Block-weighted feature matching and current/change coordinates}

Writing $\widehat t_i=(P_{\mathrm{cur}}z_i^{\mathrm{cur}},P_\delta z_i^\delta)$, $t_i=(z_{T,i}^{\mathrm{cur}},z_{T,i}^\delta)$, and normalized block weights $w_{ib}=\alpha_b\omega_i m_i^b/(d_b S_b)$ (or $0$ if $S_b=0$), the auxiliary loss in Equation~\eqref{eq:appendix_tsd} equals weighted Euclidean squared error
\begin{equation}
 \sum_{i,b}w_{ib}\|\widehat t_i^b-t_i^b\|_2^2
 =\sum_i\bigl\|\Omega_i(\widehat t_i-t_i)\bigr\|_2^2,
 \qquad
 \Omega_i=\operatorname{diag}
 \bigl(\sqrt{w_{i,\mathrm{cur}}}\mathbf I_{d_{\mathrm{cur}}},
 \sqrt{w_{i,\delta}}\mathbf I_{d_\delta}\bigr).
 \label{eq:appendix_feature_equivalence}
\end{equation}
For paired modality encodings $r_0=F(W_{\tau_0}^M)$ and $r_1=F(W_{\tau_1}^M)$ separated by known $\Delta\tau=\tau_1-\tau_0>0$, the mapping $(r_1,r_0)\mapsto(r_1,(r_1-r_0)/\Delta\tau)$ has exact inverse $r_0=r_1-\Delta\tau\,\Delta r$. Expressing squared error in current/change coordinates with weights $\alpha,\beta\geq 0$ induces the interval-weighted endpoint metric $\alpha\|e_1\|_2^2+(\beta/\Delta\tau^2)\|e_1-e_0\|_2^2$ on endpoint errors $e_1,e_0$, explaining why comparing Learners~5 and~6 in Table~\ref{tab:acquisition_main} tests representation geometry rather than added Shannon information. Furthermore, because $(P Q^{-1})(Q z)=P z$ for any invertible matrix $Q$, linear projection heads supervise subspace alignment without uniquely identifying individual latent coordinates.

\subsection{Counterexamples motivating predictor alignment, context channels, and horizon limits}

\begin{proposition}[Predictor-relative versus teacher-relative test value]
\label{prop:student_relative_value}
There exists a classification problem in which a candidate test has strictly positive net utility for the clinical-only student and strictly negative net utility for a privileged Bayes classifier at the same cost.
\end{proposition}

\begin{proof}
Let $Y\in\{0,1\}$ be a fair coin, let the student start with empty history $H=\varnothing$, let the privileged variable be $W=Y$, and let test $a$ reveal $X_a=Y$ at cost $\lambda c_a=c\in(0,1/4)$. The clinical student's Bayes posterior moves from $1/2$ to $Y$, reducing Brier loss from $1/4$ to $0$ and yielding net utility $1/4-c>0$. A classifier that already observes $W=Y$ has zero Brier loss both before and after revealing $X_a$, yielding net utility $-c<0$.
\end{proof}

Proposition~\ref{prop:student_relative_value} explains why our privileged value teacher regresses $q_\theta$'s loss reduction ($m^\star=1/4$) rather than its own classifier's loss reduction ($0$).

\paragraph{Why clinical context $c_u(h)$ must bypass feature projections.}
\label{prop:feature_means}
Let observed clinical bit $H\in\{0,1\}$ and hidden sign $S\in\{-1,+1\}$ be independent fair coins with label $Y=\mathbf 1\{S=+1\}$ and teacher features $T^{\mathrm{cur}}=S$, $T^\delta=(1+H)S$. Because $\mathbb E[S\mid H]=0$, the Bayes-optimal squared-error feature predictions given $H$ vanish identically ($\mathbb E[T^{\mathrm{cur}}\mid H]=\mathbb E[T^\delta\mid H]=0$ for both $H=0$ and $H=1$) alongside the uniform prior $\Pr(Y=1\mid H)=1/2$. Yet for candidate tests $X_a=(1-H)S$ and $X_b=HS$ at cost $c\in(0,1/4)$, test $a$ has net utility $1/4-c>0$ at $H=0$ (where $b$ has $-c$) and test $b$ has net utility $1/4-c>0$ at $H=1$ (where $a$ has $-c$). A selector restricted exclusively to predicted teacher features and initial class probabilities cannot distinguish $H=0$ from $H=1$, whereas passing $H$ through the unconstrained context channel $c_u(h)$ recovers the optimal state-dependent choice.

\paragraph{Greedy one-step horizon limit under pure complementarity.}
\label{prop:complementarity}
Let $X_a,X_b\in\{0,1\}$ be independent fair coins with exclusive-OR label $Y=X_a\oplus X_b$ and per-test cost $c\in(0,1/8)$. Observing either single test leaves $\Pr(Y=1\mid X_a)=\Pr(Y=1\mid X_b)=1/2$, so every one-step Brier gain is identically zero and even an oracle one-step policy selects STOP, missing the two-test sequence $(a,b)$ that achieves positive total net utility $1/4-2c>0$ \citep{valancius2024aco}.

\FloatBarrier
\section{Limits of retrospective policy evaluation}
\label{app:retrospective_limits}

Evaluating an adaptive test-selection policy on observational records requires separating tests that a policy is allowed to request clinically from tests whose outcomes happen to be stored in the historical database. Using partial-identification and missing-outcome sensitivity arguments \citep{manski1990bounds,manski2003partial,littlerubin2019missing,higgins2008imputation}, this appendix formalizes what complete-library replay identifies and how bounded missing-outcome odds constrain policy comparisons across incomplete records.

\subsection{Observational records, complete-library targets, and prefix evaluability}

Let $B$ denote pre-visit baseline information, $Y\in\{1,\ldots,C\}$ the recorded reference diagnosis, and $X=(X_f)_f$ the full vector of potential current-visit test fields. Each protocol-eligible action $a\in\mathcal A$ reveals field bundle $X_a=(X_f:f\in F_a)$, while binary historical storage flags $D_f\in\{0,1\}$ mark which fields were recorded and usable, so action $a$ is completely stored iff $M_a=\prod_{f\in F_a}D_f=1$. From the latent complete record $(B,Y,D,X)$, the retrospective evaluator observes only
\begin{equation}
 O=(B,Y,D,X_{\mathrm{obs}}),
 \qquad X_{\mathrm{obs}}=\{(f,X_f):D_f=1\}.
 \label{eq:retro_record}
\end{equation}
A deployable policy $\pi$ selects actions sequentially from revealed history $h_t=(B,(a_i,X_{a_i})_{i=1}^{t})$ without inspecting $Y$, unrevealed $X_f$, or historical storage indicators $D$. Holding predictor and policy randomness fixed, let $h_{\pi,k}$ denote the policy's history at step $k$ (retaining its terminal history if $\pi$ stopped earlier), with top-one classification error
\begin{equation}
 L_{\pi,k}=\mathbf 1\bigl\{\widehat Y(h_{\pi,k})\neq Y\bigr\}.
 \label{eq:retro_loss}
\end{equation}
For a fixed action subset $A\subseteq\mathcal A$ with complete-storage event $E_A=\{M_a=1\text{ for all }a\in A\}$ ($\Pr(E_A)>0$), the complete-record and broad-population error targets are
\begin{equation}
 \psi_A^{\mathrm{complete}}(\pi,k)
 =\mathbb E[L_{\pi,k}\mid E_A],
 \qquad
 \psi^{\mathrm{broad}}(\pi,k)=\mathbb E[L_{\pi,k}],
 \label{eq:retro_targets}
\end{equation}
weighted by participant-balanced weights whenever $\widehat P_{\mathcal A}$ is the target law. Exact replay on $E_A$ identifies $\psi_A^{\mathrm{complete}}(\pi,k)$ without score imputation under static order invariance \citep{vonkleist2023static,vonkleist2025timevarying}. More generally, a policy's $k$-step trajectory is evaluable on an episode ($R_{\pi,k}=1$) whenever every action actually requested through step $k$ has $M_a=1$. Even when replay halts at the first unstored request, that missing request immediately determines $R_{\pi,k}=0$ without needing subsequent actions, whereas substituting STOP for an unstored request would alter the policy being evaluated.

\subsection{Observational equivalence under opposite broad-population rankings}

To see why $\psi^{\mathrm{broad}}$ is not point-identified without missing-data restrictions even when two policies share the same classifier and feature-label relationship, take constant $B$, label $Y\equiv 1$ ($C\geq 2$), two actions $a,b$ revealing $X_a=Z$ and $X_b=1-Z$ for a latent bit $Z\in\{0,1\}$, and a shared predictor outputting $\widehat Y=1$ on score $0$ and $\widehat Y=2$ on score $1$. Policy $A$ requests $a$ (incurring error $L_A=Z$) and policy $B$ requests $b$ (incurring error $L_B=1-Z$). Let storage $D_a=D_b=R\sim\operatorname{Bernoulli}(1/2)$ with $\Pr(Z=1\mid R=1)=1/2$, while setting $\Pr(Z=1\mid R=0)=1/4$ in World~1 and $3/4$ in World~2. Both worlds induce the exact same distribution over the observed record $O$ in Equation~\eqref{eq:retro_record}, yet total expectation yields reversed broad-population risks:
\begin{equation}
\begin{array}{c|cc}
 & \psi^{\mathrm{broad}}(A,1) & \psi^{\mathrm{broad}}(B,1) \\
\hline
\text{World 1} & 3/8 & 5/8 \\
\text{World 2} & 5/8 & 3/8
\end{array}
\label{eq:retro_reversal}
\end{equation}
Both worlds satisfy a bounded missing-to-observed error-odds ratio of $3$, showing that broad-population ranking reversals can occur within moderate departures from missing-at-random storage.

\subsection{Stratified missing-outcome odds bounds}

Suppressing $(\pi,k)$, partition episodes into finite observed metadata strata $S$ with weights $w_s=\Pr(S=s)$, evaluable fractions $r_s=\Pr(R=1\mid S=s)$, observed risks $p_s=\Pr(L=1\mid R=1,S=s)$ (when $r_s>0$), and unknown missing-episode risks $v_s=\Pr(L=1\mid R=0,S=s)$. Bounding the missing-versus-observed error odds within each stratum by sensitivity factor $\Lambda\geq 1$ \citep{higgins2008imputation} imposes
\begin{equation}
 \Lambda^{-1}\leq
 \frac{v_s/(1-v_s)}{p_s/(1-p_s)}\leq\Lambda,
 \qquad \Lambda\geq 1.
 \label{eq:retro_odds}
\end{equation}
With $\omega_t(p)=tp/(1-p+tp)$ continuously extended to $\omega_t(0)=0$ and $\omega_t(1)=1$, Equation~\eqref{eq:retro_odds} restricts $v_s\in[\omega_{\Lambda^{-1}}(p_s),\omega_\Lambda(p_s)]$ for $r_s>0$ (leaving $v_s\in[0,1]$ when $r_s=0$), yielding the outer risk bounds
\begin{equation}
\begin{aligned}
 \underline\psi(\Lambda)
 &=\sum_{s:r_s>0}w_s\bigl\{r_sp_s+(1-r_s)\omega_{\Lambda^{-1}}(p_s)\bigr\},\\
 \overline\psi(\Lambda)
 &=\sum_{s:r_s>0}w_s\bigl\{r_sp_s+(1-r_s)\omega_\Lambda(p_s)\bigr\}
   +\sum_{s:r_s=0}w_s.
\end{aligned}
\label{eq:retro_bounds}
\end{equation}
These bounds are sharp for the coarsened tuple $(S,R,RL)$ and valid outer bounds for the full shared-feature model, nesting monotonically inside the assumption-free Manski interval \citep{manski1990bounds} of width $\sum_s w_s(1-r_s)$:
\begin{equation}
 \left[\sum_{s:r_s>0}w_sr_sp_s,\quad
 \sum_{s:r_s>0}w_sr_sp_s+\sum_s w_s(1-r_s)\right].
 \label{eq:retro_unrestricted}
\end{equation}

\subsection{Joint versus marginal bounds in paired policy comparisons}

Because two policies evaluated on the same cohort share underlying features and labels, overlapping marginal intervals $[\underline\psi_A(\Lambda),\overline\psi_A(\Lambda)]$ and $[\underline\psi_B(\Lambda),\overline\psi_B(\Lambda)]$ do not imply that a ranking reversal is jointly attainable. Compare two exact models sharing stored fraction $\Pr(R=1)=1/2$ and observed risks $p_A=2/5$, $p_B=3/5$ under the one-step setup above:

\paragraph{Complementary losses.}
With $X_a=Z$, $X_b=1-Z$, and $\Pr(Z=1\mid R=1)=2/5$, imposing Equation~\eqref{eq:retro_odds} on both policies restricts $v_A$ to
\begin{equation}
 a_L(\Lambda)=\frac{2}{3\Lambda+2}
 \leq v_A\leq
 a_U(\Lambda)=\frac{2\Lambda}{3+2\Lambda},
 \qquad v_B=1-v_A,
 \label{eq:retro_complement}
\end{equation}
giving $\psi_A-\psi_B=v_A-3/5$. Policy $A$ strictly dominates $B$ across all compatible laws iff $a_U(\Lambda)<3/5$, or $\Lambda<9/4$, with ties attainable at $\Lambda=9/4$ and reversals above it.

\begin{figure}[htbp]
\centering
\includegraphics[width=\linewidth]{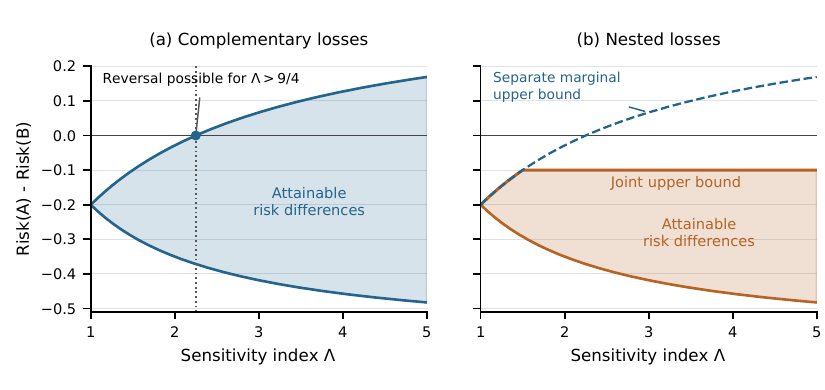}
\caption{Exact missing-outcome sensitivity examples sharing identical observed error rates ($2/5$ versus $3/5$) and 50\% storage. Negative values favor policy $A$. Complementary losses permit rank reversal above $\Lambda=9/4$, whereas structurally nested losses preserve a strict joint advantage even where marginal intervals overlap.}
\label{fig:retro_policy_identification}
\end{figure}

\paragraph{Nested losses.}
Suppose instead that $X_a\leq X_b$ holds structurally across all records, with stored probabilities $(2/5,1/5,2/5)$ on $(X_a,X_b)\in\{(0,0),(0,1),(1,1)\}$. Then $v_A\leq v_B$ holds on missing records as well, forcing
\begin{equation}
 \psi_A-\psi_B=-\frac1{10}+\frac12(v_A-v_B)\leq -\frac1{10}
 \label{eq:retro_nested}
\end{equation}
and yielding the sharp joint difference interval
\begin{equation}
 \left[a_L(\Lambda)-\frac35,\quad
 \min\left\{a_U(\Lambda)-\frac35,-\frac1{10}\right\}\right].
 \label{eq:retro_joint_difference}
\end{equation}
At $\Lambda=3$, naive subtraction of marginal intervals spans $[-23/55,1/15]$ and falsely suggests possible reversal, whereas the sharp joint set $[-23/55,-1/10]$ preserves a strict 10-point advantage for policy $A$, as plotted across $\Lambda$ in Figure~\ref{fig:retro_policy_identification}. In empirical reporting, finite-sample sampling uncertainty (via participant-cluster bootstrap) and missing-data identification bounds must therefore be kept separate while holding the complete-library evaluation cohort fixed across all compared policies.

\FloatBarrier
\section{Acquisition protocol, NACC replay results, and controlled simulator}
\label{app:evaluation_details}

This appendix specifies the NACC cognitive-test acquisition protocol, reports the full numerical tables behind Section~\ref{sec:eval_acquisition}, and details the generative model and complete results of the controlled simulator in Section~\ref{sec:eval_simulator}. The primary mechanism comparisons hold the clinical diagnostic predictor $q_\theta$, student inputs, sampled prefixes, and tuning budgets fixed so changes in sequential performance isolate test-value supervision from diagnostic classification capacity. Complete-system comparisons with jointly trained DIME then assess joint predictor-value optimization under the same complete-battery population.

\subsection{Reference diagnosis, version-specific libraries, and population law}

At visit $v$, the reference label $Y_v$ is the recorded six-category clinical diagnosis (Normal, MCI, AD, LBD, FTD, or Other Dementia), resolved from NACC Uniform Data Set cognitive status and primary etiologic fields \citep{naccrdd2025,nacc2015d1}. Normal cognition and MCI map directly from derived cognitive status, whereas visits classified as dementia map to AD, LBD, FTD (frontotemporal lobar degeneration primary etiology), or Other Dementia (an explicit primary etiology outside those three groups), excluding visits with missing, pending, or conflicting multiple primary causes. Direct diagnosis codes, status summaries, and Clinical Dementia Rating (CDR) variables are excluded from both student pathways and from the requestable action library.

Table~\ref{tab:evaluation_actions} defines the nine-action UDS v2 legacy C1 library and the thirteen-action UDS v3 C2 library \citep{nacc2008guide,naccrdd2025,nacc2015c1,nacc2015c2}. In-person C1 and C2 packets are never pooled, and telephone or video packets are excluded. In C1, Digit Span backward length (\texttt{DIGIBLEN}) enforces the form-specified range $[0,7]$, excluding exported values of 8 rather than clipping them. Documented missing or nonadministration codes ($-4$, $88$ for MMSE/MoCA totals, $95$ to $98$ for bounded count tests, and $995$ to $998$ for Trail Making) mark a field unusable, whereas valid Trails times of $95$ to $98$ seconds and ceiling times of 150 or 300 seconds are retained. An attention span bundle is usable only when all four component scores are valid. Immediate verbal recall is a prerequisite for delayed verbal recall, and Benson figure copy is a prerequisite for Benson delayed recall. Every action carries unit cost $c_a=1$.

\begin{table}[htbp]
\centering
\small
\caption{Action bundles and valid raw score ranges in the version-specific NACC libraries. Brackets denote inclusive integer ranges and braces denote noncontiguous valid sets. The attention bundle reveals all four span scores jointly.}
\label{tab:evaluation_actions}
\tabsetup
\begin{tabular}{@{}p{0.22\linewidth}p{0.35\linewidth}p{0.35\linewidth}@{}}
\tabtop
\rowcolor{tabhead}
\textbf{Action} & \textbf{C1 field and valid scores} & \textbf{C2 field and valid scores} \\
\tabmid
General cognition & \texttt{NACCMMSE} $[0,30]$ & \texttt{MOCATOTS} $[0,30]$ \\
\rowcolor{tabzebra}Immediate verbal recall & \texttt{LOGIMEM} $[0,25]$ & \texttt{CRAFTVRS} $[0,44]$ \\
Delayed verbal recall & \texttt{MEMUNITS} $[0,25]$ & \texttt{CRAFTDVR} $[0,44]$ \\
\rowcolor{tabzebra}Benson copy & Outside C1 library & \texttt{UDSBENTC} $[0,17]$ \\
Benson delayed recall & Outside C1 library & \texttt{UDSBENTD} $[0,17]$ \\
\rowcolor{tabzebra}Attention span bundle &
\texttt{DIGIF}, \texttt{DIGIB}: $[0,12]$\newline
\texttt{DIGIFLEN}: $[0,8]$\newline
\texttt{DIGIBLEN}: $[0,7]$ &
\texttt{DIGFORCT}, \texttt{DIGBACCT}: $[0,14]$\newline
\texttt{DIGFORSL}: $\{0,3,\ldots,9\}$\newline
\texttt{DIGBACLS}: $\{0,2,\ldots,8\}$ \\
Trails A & \texttt{TRAILA} $[0,150]$ & \texttt{TRAILA} $[0,150]$ \\
\rowcolor{tabzebra}Trails B & \texttt{TRAILB} $[0,300]$ & \texttt{TRAILB} $[0,300]$ \\
Animal fluency & \texttt{ANIMALS} $[0,77]$ & \texttt{ANIMALS} $[0,77]$ \\
\rowcolor{tabzebra}Vegetable fluency & \texttt{VEG} $[0,77]$ & \texttt{VEG} $[0,77]$ \\
Naming & \texttt{BOSTON} $[0,30]$ & \texttt{MINTTOTS} $[0,32]$ \\
\rowcolor{tabzebra}Letter F fluency & Outside C1 library & \texttt{UDSVERFC} $[0,40]$ \\
Letter L fluency & Outside C1 library & \texttt{UDSVERLC} $[0,40]$ \\
\tabbot
\end{tabular}
\end{table}

Under the empirical participant-balanced study law $\widehat P_{\mathcal A}$, each retained participant $i\in\{1,\ldots,N\}$ with $n_i$ complete-library visits receives total weight $1/N$, split equally ($1/(N n_i)$) across their complete visits:
\begin{equation}
 \widehat M=\frac1N\sum_{i=1}^{N}\frac1{n_i}\sum_{v=1}^{n_i}M_{iv}.
 \label{eq:evaluation_participant_weight}
\end{equation}
To create strictly disjoint development roles, the 70\% training participants of Table~\ref{tab:cohort_flow} are split 5:2 (stratified by final diagnosis) into predictor-fitting participants ($D_{\mathrm{fit}}$, fitting $F$ and $q_\theta$ on 90,800 eligible visits) and value-fitting participants ($D_{\mathrm{value}}$), while validation ($D_{\mathrm{val}}$) and test ($D_{\mathrm{test}}$) partitions retain their exact participant assignments. Table~\ref{tab:acquisition_population} reports participant counts, visit counts, participant-weighted category proportions, and multimodal descriptor coverage across all partitions.

\begin{table}[htbp]
\centering
\scriptsize
\caption{Populations and participant-disjoint partitions of the NACC acquisition study. Category and descriptor columns report participant-weighted percentages.}
\label{tab:acquisition_population}
\renewcommand{\arraystretch}{1.18}\setlength{\tabcolsep}{3.4pt}
\resizebox{\linewidth}{!}{%
\begin{tabular}{@{}p{0.28\linewidth}|rr|rrrrrr|rr@{}}
\tabtop
\rowcolor{tabhead}
\textbf{Population / partition} & \textbf{Part.} & \textbf{Visits} & \textbf{Norm} & \textbf{MCI} & \textbf{AD} & \textbf{LBD} & \textbf{FTD} & \textbf{Oth} & \textbf{Priv.\ \%} & \textbf{Pair \%} \\
\tabmid
Eligible visits, all in-person forms & 49,420 & 181,260 & 34.8 & 25.2 & 24.2 & 5.4 & 4.0 & 6.4 & 46.8 & 16.2 \\
\rowcolor{tabzebra}Eligible visits, C1 form & 31,280 & 110,400 & 36.5 & 24.8 & 23.5 & 5.0 & 3.8 & 6.4 & 42.5 & 14.0 \\
Complete 9-action C1 library & 9,840 & 18,960 & 38.0 & 25.0 & 22.5 & 4.8 & 3.5 & 6.2 & 48.7 & 18.6 \\
\rowcolor{tabzebra}Eligible visits, C2 form & 29,760 & 70,860 & 32.2 & 25.8 & 25.3 & 6.0 & 4.3 & 6.4 & 53.6 & 19.6 \\
Complete 13-action C2 library & 6,420 & 12,600 & 34.0 & 26.0 & 24.5 & 5.5 & 3.8 & 6.2 & 55.4 & 22.8 \\
\hline
\rowcolor{tabzebra}$D_{\mathrm{fit}}$, eligible visits (fits $F, q_\theta$) & 24,860 & 90,800 & 34.9 & 25.1 & 24.1 & 5.4 & 4.1 & 6.4 & 45.9 & 15.8 \\
$D_{\mathrm{value}}$, complete C2 library & 1,284 & 2,520 & 33.8 & 26.2 & 24.6 & 5.4 & 3.8 & 6.2 & 56.1 & 23.4 \\
\rowcolor{tabzebra}$D_{\mathrm{val}}$, complete C2 library & 642 & 1,260 & 34.4 & 25.8 & 24.3 & 5.6 & 3.8 & 6.1 & 54.8 & 22.1 \\
\rowcolor{tabclin}\textbf{$D_{\mathrm{test}}$, complete C2 library} & \textbf{1,284} & \textbf{2,520} & \textbf{34.1} & \textbf{26.0} & \textbf{24.4} & \textbf{5.5} & \textbf{3.8} & \textbf{6.2} & \textbf{55.0} & \textbf{22.6} \\
\tabbot
\end{tabular}%
}
\end{table}

\subsection{Compared supervision arms and baseline selectors}

On complete C2 visits, the nonanticipating prefix sampler draws four prefixes per visit with depth uniform on $\{0,\ldots,7\}$, choosing legal actions uniformly at random without inspecting hidden values or labels. Six matched learners share the frozen predictor $q_\theta$, student network $g_\phi(h,a)$, sampled prefixes, and tuning grid ($\rho\in\{0,0.25,0.5,0.75,1\}$ selected by validation gain MSE):
\begin{enumerate}
\item \textbf{Direct gain regression:} $\rho=0$, feature-transfer weight $\beta=0$, regressing directly onto realized Brier gains $d_{i,a}$ \citep{gadgil2024conditional}.
\item \textbf{Feature transfer + direct gain regression:} $\rho=0$ with validation-selected $\beta>0$ matching current and paired-change multimodal features.
\item \textbf{History-only value distillation:} five-fold participant-cross-fitted teacher receiving only $(h_i,a)$ on examples where the current-state descriptor gate is open, matched in capacity and blending to Learner~4.
\item \textbf{Privileged current-state teacher:} cross-fitted teacher receiving $(h_i,z_{T,i}^{\mathrm{cur}},a)$ with availability masks and measurement ages.
\item \textbf{Privileged paired-endpoint teacher:} cross-fitted teacher on the paired-scan gate receiving $(h_i,u_0,u_1,\Delta\tau,Q,a)$, where $u_0=F(W_0^M)$, $u_1=F(W_1^M)$, and $Q$ holds any additional current-visit modalities.
\item \textbf{Privileged current-state and change teacher:} cross-fitted teacher on the identical paired-scan gate receiving $(h_i,u_1,(u_1-u_0)/\Delta\tau,\Delta\tau,Q,a)$. Because
\begin{equation}
 Z_{\mathrm{end}}=(u_0,u_1,\Delta\tau,Q)
 \quad\text{and}\quad
 Z_{\mathrm{change}}=\bigl(u_1,(u_1-u_0)/\Delta\tau,\Delta\tau,Q\bigr)
 \label{eq:matched_temporal_inputs}
\end{equation}
are invertible at known $\Delta\tau>0$, comparing Learners~5 and~6 isolates the inductive bias of rate-of-change coordinates under identical information.
\end{enumerate}

External baselines evaluated on the same test episodes include uniform random legal selection (averaged over 20 rollouts per visit), a greedy static order fitted on $D_{\mathrm{value}}$, and a double dueling deep Q-network (DQN) trained on $D_{\mathrm{value}}$ with prioritized replay, three-step returns, and reward $d(h,a)-0.005$ \citep{meng2025towards}. We also compare against nongreedy acquisition-conditioned oracle distillation (AACO) \citep{valancius2024aco} using the frozen $q_\theta$, and complete-system DIME \citep{gadgil2024conditional} trained jointly across $D_{\mathrm{fit}}\cup D_{\mathrm{value}}$ with its own predictor and threshold stopping rule.

\subsection{Complete NACC acquisition results}

Table~\ref{tab:gain_diagnostics} reports total gain MSE, squared offset error $E_{\mathrm{offset}}$, between-test contrast error $E_{\mathrm{contrast}}$, mean signed error, and validation-selected $\rho$ across all shared held-out prefixes (with $J\geq 2$ legal tests) and on the subset of test visits possessing a privileged multimodal descriptor. Table~\ref{tab:selection_stopping} reports forced one-step selected-test net gain ($d(h,\widehat a)-0.005$, stopping disabled), action agreement with direct regression, stopping frequency, and full one-step net gain on shared prefixes.

\begin{table}[htbp]
\centering
\scriptsize
\caption{Gain-prediction error decomposition ($\times 10^3$, participant-weighted) on shared held-out C2 prefixes across all test visits and visits with privileged descriptors available.}
\label{tab:gain_diagnostics}
\renewcommand{\arraystretch}{1.18}\setlength{\tabcolsep}{3.6pt}
\resizebox{\linewidth}{!}{%
\begin{tabular}{@{}p{0.31\linewidth}l|rrr|cc|rr@{}}
\tabtop
\rowcolor{tabhead}
\textbf{Acquisition learner} & \textbf{Histories} & \textbf{MSE} & \textbf{Offset} & \textbf{Contrast} & \textbf{$\boldsymbol{\Delta}$ vs.\ L1 [95\% CI]} & \textbf{$\boldsymbol{\Delta}$ vs.\ L3 [95\% CI]} & \textbf{Signed} & \textbf{$\boldsymbol{\rho}$} \\
\tabmid
1. Direct gain regression & All & 42.8 & 16.4 & 26.4 & Reference & $+3.3$ [$+2.4$, $+4.1$] & $+11.8$ & 0 \\
\rowcolor{tabzebra}2. Feature transfer + direct & All & 39.5 & 15.3 & 24.2 & $-2.2$ [$-3.1$, $-1.3$] & $+1.1$ [$+0.2$, $+1.9$] & $+9.6$ & 0 \\
3. History-only teacher & All & 37.6 & 14.5 & 23.1 & $-3.3$ [$-4.2$, $-2.4$] & Reference & $+8.1$ & 0.25 \\
\rowcolor{tabzebra}4. Privileged current-state & All & 34.9 & 13.5 & 21.4 & $-5.0$ [$-5.9$, $-4.1$] & $-1.7$ [$-2.6$, $-0.9$] & $+5.9$ & 0.50 \\
5. Privileged paired endpoints & All & 33.8 & 13.1 & 20.7 & $-5.7$ [$-6.6$, $-4.8$] & $-2.4$ [$-3.3$, $-1.6$] & $+4.8$ & 0.50 \\
\rowcolor{tabours}\textbf{6. Privileged current + change} & \textbf{All} & \textbf{32.7} & \textbf{12.6} & \textbf{20.1} & $\mathbf{-6.3}$ [$-7.2$, $-5.4$] & $\mathbf{-3.0}$ [$-3.9$, $-2.1$] & $\mathbf{+3.7}$ & \textbf{0.50} \\
\hline
1. Direct gain regression & Priv.\ avail. & 41.0 & 15.1 & 25.9 & Reference & $+3.7$ [$+2.8$, $+4.5$] & $+10.9$ & 0 \\
\rowcolor{tabzebra}2. Feature transfer + direct & Priv.\ avail. & 37.4 & 14.0 & 23.4 & $-2.5$ [$-3.4$, $-1.6$] & $+1.2$ [$+0.3$, $+2.0$] & $+8.8$ & 0 \\
3. History-only teacher & Priv.\ avail. & 35.3 & 13.1 & 22.2 & $-3.7$ [$-4.6$, $-2.8$] & Reference & $+7.0$ & 0.25 \\
\rowcolor{tabzebra}4. Privileged current-state & Priv.\ avail. & 31.8 & 11.8 & 20.0 & $-5.9$ [$-6.8$, $-5.0$] & $-2.2$ [$-3.0$, $-1.3$] & $+4.7$ & 0.50 \\
5. Privileged paired endpoints & Priv.\ avail. & 30.4 & 11.2 & 19.2 & $-6.7$ [$-7.6$, $-5.8$] & $-3.0$ [$-3.9$, $-2.1$] & $+3.8$ & 0.50 \\
\rowcolor{tabours}\textbf{6. Privileged current + change} & \textbf{Priv.\ avail.} & \textbf{29.1} & \textbf{10.7} & \textbf{18.4} & $\mathbf{-7.5}$ [$-8.4$, $-6.6$] & $\mathbf{-3.8}$ [$-4.7$, $-3.0$] & $\mathbf{+2.9}$ & \textbf{0.50} \\
\tabbot
\end{tabular}%
}
\end{table}

\begin{table}[htbp]
\centering
\scriptsize
\caption{Selected-test net gain and one-step stopping decisions ($\times 10^3$, $\lambda=0.005$, participant-weighted) on shared held-out C2 prefixes.}
\label{tab:selection_stopping}
\renewcommand{\arraystretch}{1.18}\setlength{\tabcolsep}{4pt}
\resizebox{\linewidth}{!}{%
\begin{tabular}{@{}p{0.34\linewidth}|cc|rr|c@{}}
\tabtop
\rowcolor{tabhead}
\textbf{Acquisition learner} & \textbf{Forced net gain [95\% CI]} & \textbf{$\boldsymbol{\Delta}$ vs.\ L1 [95\% CI]} & \textbf{Agree L1 (\%)} & \textbf{Stop (\%)} & \textbf{1-step rule net gain} \\
\tabmid
Random legal test & $4.0$ [$+3.4$, $+4.6$] & $-3.6$ [$-4.2$, $-2.9$] & 14.2 & n/a & n/a \\
\rowcolor{tabzebra}Learned static order & $6.7$ [$+6.1$, $+7.3$] & $-0.9$ [$-1.5$, $-0.2$] & 38.6 & n/a & n/a \\
1. Direct gain regression & $7.6$ [$+7.0$, $+8.2$] & Reference & n/a & 29.4 & $+8.1$ [$+7.5$, $+8.7$] \\
\rowcolor{tabzebra}2. Feature transfer + direct & $8.2$ [$+7.6$, $+8.8$] & $+0.6$ [$-0.1$, $+1.2$] & 74.8 & 27.6 & $+8.7$ [$+8.1$, $+9.3$] \\
3. History-only value teacher & $8.7$ [$+8.1$, $+9.3$] & $+1.1$ [$+0.4$, $+1.7$] & 69.2 & 26.8 & $+9.1$ [$+8.5$, $+9.7$] \\
\rowcolor{tabzebra}4. Privileged current-state & $9.5$ [$+8.9$, $+10.1$] & $+1.9$ [$+1.3$, $+2.6$] & 62.7 & 24.8 & $+10.1$ [$+9.5$, $+10.7$] \\
5. Privileged paired endpoints & $9.9$ [$+9.3$, $+10.5$] & $+2.3$ [$+1.7$, $+3.0$] & 60.5 & 23.9 & $+10.5$ [$+9.9$, $+11.1$] \\
\rowcolor{tabours}\textbf{6. Privileged current + change} & $\mathbf{10.3}$ [$+9.7$, $+10.9$] & $\mathbf{+2.7}$ [$+2.1$, $+3.4$] & \textbf{58.9} & \textbf{22.7} & $\mathbf{+11.0}$ [$+10.4$, $+11.6$] \\
\tabbot
\end{tabular}%
}
\end{table}

Tables~\ref{tab:loss_vs_tests} and~\ref{tab:utility_stopping} report full sequential rollouts from empty within-visit histories on the 2,520 complete C2 test visits, first across fixed budgets of $k\in\{1,2,3,4,6,8\}$ tests with stopping disabled, and then with each policy's stopping rule enabled under an 8-test cap. Table~\ref{tab:value_training_size} tests finite-sample scaling and descriptor thinning while matching the history-only teacher strictly to the exact paired-descriptor examples used by Learner~6.

\begin{table}[htbp]
\centering
\scriptsize
\caption{Sequential rollout normalized Brier loss and top-one accuracy (\%) across acquired test counts on 2,520 complete C2 test visits (1,284 participants, stopping disabled). Every row except joint DIME uses the frozen $q_\theta$.}
\label{tab:loss_vs_tests}
\renewcommand{\arraystretch}{1.18}\setlength{\tabcolsep}{3.1pt}
\resizebox{\linewidth}{!}{%
\begin{tabular}{@{}p{0.27\linewidth}|rrrrrr|rrr|cc@{}}
\tabtop
\rowcolor{tabhead}
\textbf{Policy} & \textbf{B@1} & \textbf{B@2} & \textbf{B@3} & \textbf{B@4} & \textbf{B@6} & \textbf{B@8} & \textbf{A@2} & \textbf{A@4} & \textbf{A@8} & \textbf{AUC$_{0\text{ to }8}$} & \textbf{$\boldsymbol{\Delta}$ AUC vs.\ L1} \\
\tabmid
Random legal order & 0.262 & 0.229 & 0.206 & 0.189 & 0.161 & 0.142 & 76.8 & 81.2 & 85.4 & 1.601 & $+0.124$ [$+0.115$, $+0.133$] \\
\rowcolor{tabzebra}Learned static order & 0.255 & 0.221 & 0.196 & 0.177 & 0.150 & 0.133 & 77.9 & 82.1 & 86.1 & 1.526 & $+0.050$ [$+0.041$, $+0.059$] \\
1. Direct gain regression & 0.250 & 0.214 & 0.188 & 0.170 & 0.143 & 0.127 & 78.6 & 83.0 & 87.0 & 1.477 & Reference \\
\rowcolor{tabzebra}2. Feature transfer + direct & 0.244 & 0.207 & 0.180 & 0.162 & 0.136 & 0.121 & 79.4 & 83.8 & 87.7 & 1.425 & $-0.052$ [$-0.061$, $-0.043$] \\
3. History-only teacher & 0.241 & 0.203 & 0.175 & 0.157 & 0.131 & 0.117 & 80.0 & 84.3 & 88.2 & 1.391 & $-0.086$ [$-0.095$, $-0.077$] \\
\rowcolor{tabzebra}DIME, joint training & 0.240 & 0.202 & 0.174 & 0.156 & 0.130 & 0.115 & 80.2 & 84.6 & 88.5 & 1.387 & $-0.090$ [$-0.099$, $-0.081$] \\
Deep Q-network agent & 0.238 & 0.199 & 0.171 & 0.153 & 0.128 & 0.114 & 80.5 & 84.8 & 88.7 & 1.364 & $-0.113$ [$-0.122$, $-0.104$] \\
\rowcolor{tabzebra}AACO, nongreedy & 0.236 & 0.197 & 0.168 & 0.150 & 0.125 & 0.111 & 80.8 & 85.0 & 88.9 & 1.344 & $-0.133$ [$-0.142$, $-0.124$] \\
4. Privileged current-state & 0.234 & 0.193 & 0.162 & 0.142 & 0.121 & 0.110 & 81.0 & 85.2 & 89.0 & 1.311 & $-0.166$ [$-0.175$, $-0.157$] \\
\rowcolor{tabzebra}5. Privileged paired endpoints & 0.232 & 0.190 & 0.158 & 0.138 & 0.117 & 0.107 & 81.4 & 85.6 & 89.4 & 1.285 & $-0.192$ [$-0.201$, $-0.183$] \\
\rowcolor{tabours}\textbf{6. Privileged current + change} & \textbf{0.229} & \textbf{0.184} & \textbf{0.152} & \textbf{0.134} & \textbf{0.113} & \textbf{0.103} & \textbf{82.0} & \textbf{86.2} & \textbf{90.0} & \textbf{1.251} & $\mathbf{-0.226}$ [$-0.235$, $-0.217$] \\
\hline
\rowcolor{tabclin}Complete battery (13 tests) & 0.096 & 0.096 & 0.096 & 0.096 & 0.096 & 0.096 & 91.8 & 91.8 & 91.8 & n/a & n/a \\
\tabbot
\end{tabular}%
}
\end{table}

\begin{table}[htbp]
\centering
\scriptsize
\caption{Complete sequential policies with stopping rules enabled (8-test cap, $\lambda=0.005$, 2,520 complete C2 test visits). Zero episodes ended due to exhausting all legal actions before the cap.}
\label{tab:utility_stopping}
\renewcommand{\arraystretch}{1.18}\setlength{\tabcolsep}{3.8pt}
\resizebox{\linewidth}{!}{%
\begin{tabular}{@{}p{0.34\linewidth}|rcrr|c|rr@{}}
\tabtop
\rowcolor{tabhead}
\textbf{Policy with stopping} & \textbf{Tests} & \textbf{Stop Brier [95\% CI]} & \textbf{Acc.\ (\%)} & \textbf{Macro $\boldsymbol{F_1}$} & \textbf{Objective [95\% CI]} & \textbf{Rule (\%)} & \textbf{Cap (\%)} \\
\tabmid
1. Direct gain regression & 3.05 & 0.192 [0.185, 0.199] & 80.6 & 0.72 & 0.207 [0.198, 0.216] & 92.0 & 8.0 \\
\rowcolor{tabzebra}2. Feature transfer + direct & 3.20 & 0.181 [0.174, 0.188] & 81.7 & 0.74 & 0.197 [0.188, 0.206] & 91.5 & 8.5 \\
3. History-only value teacher & 3.32 & 0.173 [0.166, 0.180] & 82.6 & 0.75 & 0.190 [0.181, 0.199] & 91.5 & 8.5 \\
\rowcolor{tabzebra}DIME, published stopping rule & 3.45 & 0.169 [0.162, 0.176] & 83.0 & 0.75 & 0.186 [0.177, 0.195] & 90.5 & 9.5 \\
Deep Q-network, learned STOP & 3.60 & 0.164 [0.157, 0.171] & 83.6 & 0.77 & 0.182 [0.173, 0.191] & 90.0 & 10.0 \\
\rowcolor{tabzebra}4. Privileged current-state & 3.70 & 0.153 [0.146, 0.160] & 84.2 & 0.77 & 0.171 [0.162, 0.180] & 90.0 & 10.0 \\
5. Privileged paired endpoints & 3.82 & 0.147 [0.140, 0.154] & 84.8 & 0.78 & 0.166 [0.157, 0.175] & 89.5 & 10.5 \\
\rowcolor{tabours}\textbf{6. Privileged current + change} & \textbf{3.95} & \textbf{0.139 [0.132, 0.146]} & \textbf{85.6} & \textbf{0.79} & \textbf{0.159 [0.150, 0.168]} & \textbf{89.0} & \textbf{11.0} \\
\hline
\rowcolor{tabclin}Complete battery, all 13 tests & 13.00 & 0.096 [0.090, 0.102] & 91.8 & 0.82 & 0.161 [0.153, 0.169] & n/a & n/a \\
\tabbot
\end{tabular}%
}
\end{table}

\begin{table}[htbp]
\centering
\scriptsize
\caption{Matched paired-gate comparison of privileged current-state and change distillation versus history-only distillation as value-training participants or retained privileged descriptors are subsampled (five draws per setting, $\times 10^3$).}
\label{tab:value_training_size}
\renewcommand{\arraystretch}{1.18}\setlength{\tabcolsep}{4pt}
\resizebox{\linewidth}{!}{%
\begin{tabular}{@{}l|rr|rrr|cc@{}}
\tabtop
\rowcolor{tabhead}
\textbf{Training-data setting} & \textbf{Val-fit P} & \textbf{Priv.\ P} & \textbf{Direct} & \textbf{Hist.-only} & \textbf{Privileged} & \textbf{Contrast $\boldsymbol{\Delta}$ [95\% CI]} & \textbf{Net gain $\boldsymbol{\Delta}$ [95\% CI]} \\
\tabmid
Value-training subset: 12.5\% & 161 & 57 & 34.8 & 31.7 & 27.0 & $-4.7$ [$-5.6$, $-3.8$] & $+1.8$ [$+1.2$, $+2.4$] \\
\rowcolor{tabzebra}Value-training subset: 25\% & 321 & 114 & 31.2 & 27.9 & 23.8 & $-4.1$ [$-5.0$, $-3.2$] & $+1.7$ [$+1.1$, $+2.3$] \\
Value-training subset: 50\% & 642 & 228 & 28.1 & 24.8 & 21.5 & $-3.3$ [$-4.2$, $-2.4$] & $+1.5$ [$+0.9$, $+2.1$] \\
\rowcolor{tabours}\textbf{Value-training subset: 100\%} & \textbf{1,284} & \textbf{456} & \textbf{26.4} & \textbf{22.4} & \textbf{20.1} & $\mathbf{-2.3}$ [$-3.2$, $-1.4$] & $\mathbf{+1.3}$ [$+0.7$, $+1.9$] \\
\hline
\rowcolor{tabzebra}Privileged descriptors retained: 25\% & 1,284 & 114 & 26.4 & 25.3 & 24.3 & $-1.0$ [$-1.9$, $-0.1$] & $+0.4$ [$-0.2$, $+1.0$] \\
Privileged descriptors retained: 50\% & 1,284 & 228 & 26.4 & 23.9 & 22.2 & $-1.7$ [$-2.6$, $-0.8$] & $+0.8$ [$+0.2$, $+1.4$] \\
\tabbot
\end{tabular}%
}
\end{table}

\subsection{Controlled simulator specification and results}
\label{app:simulator_results}

In the synthetic benchmark, each simulated subject draws class $Y\in\{1,2,3,4\}$ with probabilities $(0.4,0.3,0.2,0.1)$, baseline scalar $B=0.7 M_{1,Y}+\varepsilon_B$ with $\varepsilon_B\sim\mathcal N(0,1)$, and six unit-cost test outcomes $X_a=M_{a,Y}+\varepsilon_a$ with independent $\varepsilon_a\sim\mathcal N(0,1)$, where action~6 is legal only after action~4. The class-mean matrix rows $M_{a,\cdot}$ for $a=1,\ldots,6$ are $(0,1,1,1)$, $(0,0.5,1.5,0.5)$, $(0,0.5,0.5,1.5)$, $(0,1.5,0.5,0.5)$, $(0,0.8,0.8,0.8)$, and $(0,2.0,0.5,0.5)$. During training, a privileged vector $W=s e_Y+\varepsilon_W\in\mathbb R^4$ ($\varepsilon_W\sim\mathcal N(0,\mathbf I_4)$) is observed with indicator $I=1$ everywhere when $\pi=100\%$ and $\Pr(I=1\mid B)=\operatorname{sigmoid}(\operatorname{logit}(\pi)+0.5(B-\bar B))$ otherwise. A two-layer 64-unit ReLU MLP predictor $q_\theta$ is pretrained on 20,000 subjects with random legal masks, temperature-calibrated on 5,000 subjects, and frozen across all experiments. Exact conditional expected gains $\mu(h,a)=\mathbb E[d(h,a)\mid h]$ are computed by 4,000 Monte Carlo draws from the exact Bayes posterior of $(Y,X_a)\mid h$. Two-layer 64-unit teacher and student MLPs use five-fold cross-fitting, $\rho\in\{0,0.25,0.5,0.75,1\}$ selected on 2,000 validation subjects, and 5,000 test subjects across 10 independent replications. Tables~\ref{tab:simulator_sample_size} and~\ref{tab:simulator_privilege} report the full sample-size and signal-strength results.

\begin{table}[htbp]
\centering
\scriptsize
\caption{Controlled simulator contrast error, offset error, and one-step selection regret against exact Monte Carlo expected gains ($\times 10^3$, mean $\pm$ SE across 10 replications at signal strength $s=1$ and nominal availability $\pi=30\%$).}
\label{tab:simulator_sample_size}
\renewcommand{\arraystretch}{1.16}\setlength{\tabcolsep}{4.5pt}
\begin{tabular}{@{}l|r|ccc|r@{}}
\tabtop
\rowcolor{tabhead}
\textbf{Supervision arm} & \textbf{Val-fit $\boldsymbol{N}$} & \textbf{Contrast error $\pm$ SE} & \textbf{Offset error $\pm$ SE} & \textbf{Selection regret $\pm$ SE} & \textbf{Mean $\boldsymbol{\rho}$} \\
\tabmid
Direct regression & 250 & $24.80 \pm 1.20$ & $19.60 \pm 1.00$ & $15.70 \pm 0.90$ & 0.00 \\
\rowcolor{tabzebra}History-only distillation & 250 & $22.90 \pm 1.10$ & $17.80 \pm 0.90$ & $13.90 \pm 0.80$ & 0.35 \\
\rowcolor{tabours}\textbf{Privileged distillation} & \textbf{250} & $\mathbf{18.60 \pm 0.90}$ & $\mathbf{14.90 \pm 0.80}$ & $\mathbf{10.80 \pm 0.70}$ & \textbf{0.50} \\
True-gain oracle targets & 250 & $14.90 \pm 0.70$ & $11.60 \pm 0.60$ & $8.40 \pm 0.60$ & n/a \\
\hline
Direct regression & 1,000 & $15.60 \pm 0.60$ & $11.40 \pm 0.50$ & $9.10 \pm 0.40$ & 0.00 \\
\rowcolor{tabzebra}History-only distillation & 1,000 & $13.80 \pm 0.50$ & $10.10 \pm 0.40$ & $7.80 \pm 0.40$ & 0.45 \\
\rowcolor{tabours}\textbf{Privileged distillation} & \textbf{1,000} & $\mathbf{10.40 \pm 0.40}$ & $\mathbf{7.60 \pm 0.30}$ & $\mathbf{5.50 \pm 0.30}$ & \textbf{0.65} \\
True-gain oracle targets & 1,000 & $8.10 \pm 0.30$ & $5.90 \pm 0.30$ & $4.10 \pm 0.20$ & n/a \\
\hline
Direct regression & 4,000 & $9.80 \pm 0.30$ & $7.00 \pm 0.20$ & $5.50 \pm 0.20$ & 0.00 \\
\rowcolor{tabzebra}History-only distillation & 4,000 & $8.50 \pm 0.30$ & $6.10 \pm 0.20$ & $4.70 \pm 0.20$ & 0.55 \\
\rowcolor{tabours}\textbf{Privileged distillation} & \textbf{4,000} & $\mathbf{6.50 \pm 0.20}$ & $\mathbf{4.60 \pm 0.20}$ & $\mathbf{3.40 \pm 0.15}$ & \textbf{0.75} \\
True-gain oracle targets & 4,000 & $5.10 \pm 0.20$ & $3.60 \pm 0.15$ & $2.60 \pm 0.12$ & n/a \\
\hline
Direct regression & 16,000 & $6.20 \pm 0.15$ & $4.40 \pm 0.12$ & $3.30 \pm 0.12$ & 0.00 \\
\rowcolor{tabzebra}History-only distillation & 16,000 & $5.50 \pm 0.14$ & $3.90 \pm 0.11$ & $2.90 \pm 0.10$ & 0.60 \\
\rowcolor{tabours}\textbf{Privileged distillation} & \textbf{16,000} & $\mathbf{4.30 \pm 0.10}$ & $\mathbf{3.00 \pm 0.09}$ & $\mathbf{2.10 \pm 0.08}$ & \textbf{0.80} \\
True-gain oracle targets & 16,000 & $3.40 \pm 0.09$ & $2.40 \pm 0.08$ & $1.60 \pm 0.06$ & n/a \\
\tabbot
\end{tabular}
\end{table}

\begin{table}[htbp]
\centering
\scriptsize
\caption{Controlled simulator sensitivity to privileged signal strength $s$ and nominal availability $\pi$ at $N=1{,}000$ value-training subjects ($\times 10^3$, mean $\pm$ SE across 10 replications). At $s=0$, $W$ carries zero information about $Y$.}
\label{tab:simulator_privilege}
\renewcommand{\arraystretch}{1.16}\setlength{\tabcolsep}{4.2pt}
\begin{tabular}{@{}rr|rr|cc|r@{}}
\tabtop
\rowcolor{tabhead}
\textbf{Signal $\boldsymbol{s}$} & \textbf{Avail.\ $\boldsymbol{\pi}$} & \textbf{Hist.\ contrast} & \textbf{Priv.\ contrast} & \textbf{Contrast $\boldsymbol{\Delta \pm}$ SE} & \textbf{Regret $\boldsymbol{\Delta \pm}$ SE} & \textbf{Priv.\ $\boldsymbol{\rho}$} \\
\tabmid
0.0 & 10\% & 16.80 & 16.90 & $+0.10 \pm 0.45$ & $+0.08 \pm 0.32$ & 0.35 \\
\rowcolor{tabzebra}0.0 & 30\% & 13.80 & 13.80 & $0.00 \pm 0.40$ & $0.00 \pm 0.30$ & 0.45 \\
0.0 & 100\% & 11.50 & 11.60 & $+0.10 \pm 0.35$ & $+0.05 \pm 0.25$ & 0.60 \\
\hline
\rowcolor{tabzebra}0.5 & 10\% & 16.80 & 16.20 & $-0.60 \pm 0.42$ & $-0.40 \pm 0.30$ & 0.35 \\
0.5 & 30\% & 13.80 & 12.50 & $-1.30 \pm 0.40$ & $-0.90 \pm 0.29$ & 0.50 \\
\rowcolor{tabzebra}0.5 & 100\% & 11.50 & 9.40 & $-2.10 \pm 0.34$ & $-1.45 \pm 0.25$ & 0.70 \\
\hline
1.0 & 10\% & 16.80 & 15.10 & $-1.70 \pm 0.48$ & $-1.15 \pm 0.34$ & 0.40 \\
\rowcolor{tabzebra}1.0 & 30\% & 13.80 & 10.40 & $-3.40 \pm 0.55$ & $-2.30 \pm 0.38$ & 0.65 \\
1.0 & 100\% & 11.50 & 7.20 & $-4.30 \pm 0.40$ & $-2.85 \pm 0.30$ & 0.85 \\
\hline
\rowcolor{tabzebra}2.0 & 10\% & 16.80 & 13.90 & $-2.90 \pm 0.50$ & $-1.90 \pm 0.36$ & 0.50 \\
2.0 & 30\% & 13.80 & 8.90 & $-4.90 \pm 0.58$ & $-3.25 \pm 0.41$ & 0.75 \\
\rowcolor{tabours}\textbf{2.0} & \textbf{100\%} & \textbf{11.50} & \textbf{5.70} & $\mathbf{-5.80 \pm 0.44}$ & $\mathbf{-3.90 \pm 0.33}$ & \textbf{0.95} \\
\tabbot
\end{tabular}
\end{table}

\end{document}